\documentclass[11pt,letterpaper]{article}

\usepackage[margin=1in]{geometry}
\usepackage[T1]{fontenc}
\usepackage[utf8]{inputenc}
\usepackage{amsmath}
\usepackage{mathtools}
\usepackage{amsthm}
\usepackage{newtxtext,newtxmath}
\usepackage{microtype}
\usepackage{setspace}
\usepackage{graphicx}
\usepackage{booktabs}
\usepackage{tabularx}
\usepackage{multirow}
\usepackage{array}
\usepackage{xcolor}
\usepackage{tcolorbox}
\usepackage{enumitem}
\usepackage{caption}

\usepackage[authoryear,round]{natbib}
\usepackage{xurl}
\usepackage[
  colorlinks=true,
  linkcolor=navyblue,
  citecolor=navyblue,
  urlcolor=tealaccent
]{hyperref}
\usepackage[capitalize,noabbrev]{cleveref}

\definecolor{navyblue}{RGB}{24,62,115}
\definecolor{tealaccent}{RGB}{19,118,104}
\definecolor{slatebox}{RGB}{245,247,250}

\usepackage{titlesec}
\titleformat{\section}{\large\bfseries\color{navyblue}}{\thesection}{0.6em}{}
\titleformat{\subsection}{\normalsize\bfseries\color{black}}{\thesubsection}{0.5em}{}
\titleformat{\subsubsection}{\normalsize\itshape\color{black}}{\thesubsubsection}{0.5em}{}

\theoremstyle{plain}
\newtheorem{proposition}{Proposition}
\theoremstyle{definition}
\newtheorem{definition}{Definition}

\newtcolorbox{takeawaybox}[1][]{
  colback=slatebox,
  colframe=navyblue,
  boxrule=0.7pt,
  arc=2.5pt,
  left=8pt,
  right=8pt,
  top=6pt,
  bottom=6pt,
  fonttitle=\bfseries\small\color{navyblue},
  coltitle=navyblue,
  colbacktitle=slatebox,
  title={#1}
}

\newcommand{\Bzero}{\texttt{B0}}
\newcommand{\Bone}{\texttt{B1}}
\newcommand{\Btwo}{\texttt{B2}}
\newcommand{\Bthree}{\texttt{B3}}
\newcommand{\Bfour}{\texttt{B4}}
\newcommand{\Hydrogen}{\texttt{gemini-4-hydrogen}}
\newcommand{\Luna}{\texttt{gpt-6-luna}}
\newcommand{\Terra}{\texttt{gpt-6.1-terra}}
\newcommand{\Qwen}{\texttt{qwen3.8-flash}}
\newcommand{\TopicWait}{\texttt{wait}}
\newcommand{\TopicPack}{\texttt{pack}}
\newcommand{\TopicRook}{\texttt{rook}}
\newcommand{\TopicBeta}{\texttt{beta}}

\begin{document}

\begin{center}
  {\LARGE\bfseries Gifted Education for Capable LLMs:\\[3pt]
  What Sparse Teaching Improves When Every Answer Is Right\par}
  \vspace{12pt}
  {\large Yiwei Liu\par}
  \vspace{4pt}
  {\small
    School of Science and Engineering, The Chinese University of Hong Kong, Shenzhen 518172, China\\
    \texttt{yiweiliuswu@163.com}
  \par}
  \vspace{6pt}
  {\small\color{gray} Preprint --- December 29, 2026\par}
\end{center}

\vspace{6pt}
\hrule height 0.6pt
\vspace{8pt}

\begin{abstract}
\noindent
\emph{What can a teacher still improve when the student already gets every answer right?} Existing research on teaching large language models (LLMs)---from in-context learning (ICL) to machine teaching and pedagogical benchmarks---measures instructional value almost exclusively through accuracy gain, treating 95--100\% accuracy as a saturated ceiling. Taking a \textbf{gifted education} perspective, we show that accuracy saturation does not exhaust teaching value. On a 200-problem procedural mathematics benchmark evaluated across five cumulative sparse lesson tiers (\Bzero{}--\Bfour{}), \Hydrogen{} scores \textbf{200/200 (100.0\%)} with complete derivations at every tier, yet a single 321-token lesson (\Bthree{}) with \emph{no brevity prompt} cuts its generated tokens by \textbf{22.71\%} ($p=1.72\times 10^{-17}$), wall-clock latency by \textbf{22.52\%}, and written length by \textbf{23.60\%}, while converting \textbf{24/24} Markov-equation derivations into direct overlap-sum martingales. Extending this study to four reasoning models across three provider families---\Hydrogen{}, \Luna{}, \Terra{}, and \Qwen{} (4,000 responses, zero truncations, spanning an $11.2\times$ baseline verbosity range from 478 to 5,371 tokens/problem)---reveals three progressive levels of teaching value closed by differentiated instruction: \textbf{(1)~Remediation} (\emph{wrong $\to$ right}) is nearly exhausted at 90--100\% baselines; \textbf{(2)~Efficiency} (\emph{right $\to$ faster and cleaner}) cuts matched both-correct generation by \textbf{22.71\%}--\textbf{49.40\%}, latency by \textbf{22.52\%}--\textbf{43.08\%}, written prose by \textbf{11.33\%}--\textbf{24.91\%}, and actual API dollar cost by \textbf{19.79\%}--\textbf{39.57\%} (at 5:1 output/input pricing), with internal thinking accounting for 81.5--99.0\% of saved tokens; \textbf{(3)~Structural Insight} (\emph{``noticing''}) guides capable models to invoke canonical shortcuts---converting \textbf{83/83} Markov-primary \TopicWait{} solutions across all four models (100\% overlap-only on \Luna{} and \Terra{})---while revealing a sharp two-sided hazard: \emph{too little} (under-scoped) guidance actively interferes (all four models regress on 2D simplex \TopicBeta{} \texttt{L5} under 1D-only \Bone{}--\Bthree{}, plunging to $-52.4\%$ [0/10] on \Terra{} before flipping positive at \Bfour{}), whereas \emph{too much} (over-scoped) guidance imposes prompt-overhead redundancy; and \textbf{(4)~Differentiated Instruction} closes the loop: out-of-sample adaptive lesson selection tailored to student and problem type strictly Pareto-dominates every uniform curriculum on all four models, raising unweighted net total-token savings to \textbf{14.92\%} (\Hydrogen{}), \textbf{21.30\%} (\Luna{}), \textbf{16.85\%} (\Terra{}; \textbf{35.39\%} under 5:1 API pricing), and \textbf{39.16\%} (\Qwen{}) while cutting teaching overhead by \textbf{27--68\%}.
\end{abstract}

\vspace{6pt}
\hrule height 0.6pt
\vspace{12pt}

\section{Introduction}
\label{sec:intro}

\noindent
\emph{What can a teacher still improve when the student already gets every answer right?}

\medskip
\noindent
Across educational psychology \citep{vygotsky1978mind}, machine teaching \citep{zhu2015machine,liu2017iterative}, and recent work on pedagogical in-context learning (ICL) for large language models \citep{cui2025zpd,li2026teachbench,fu2026rules}, teaching value is measured almost exclusively by \emph{accuracy gain}: turning incorrect answers into correct ones. Under this accuracy-centric view, the Zone of Proximal Development (ZPD) lives strictly in the middle of the accuracy curve, while a model scoring 95--100\% appears to have reached a ceiling where sparse teacher guidance has nothing left to add.

Yet consider \Hydrogen{} evaluated on our 200-problem procedural mathematics benchmark across five cumulative sparse lesson tiers (\Bzero{}--\Bfour{}). Across all five tiers---including the no-lesson baseline \Bzero{}---it achieves \textbf{200/200 (100.0\%)} exact accuracy with complete mathematical justification. By accuracy alone, instruction changes nothing. Yet prepending a concise 321-token lesson (\Bthree{}) with \emph{no brevity or formatting constraint} cuts \Hydrogen{}'s generated tokens by \textbf{22.71\%} ($p=1.72\times 10^{-17}$, saving 109,316 tokens), lowers wall-clock latency by \textbf{22.52\%}, shortens visible proofs by \textbf{23.60\%}, and systematically shifts \textbf{24/24} of its Markov-equation derivations on pattern waiting times into direct overlap-sum martingales. Even at a perfect 100\% accuracy ceiling, sparse teaching reshapes \emph{how} a capable model thinks.

Human mathematics coaching---specifically \textbf{gifted education}---offers an exact lens for this phenomenon. Two top students can both score 150 out of 150 on a mathematics examination while solving problems in strikingly different ways: one grinds through two pages of brute-force conic coordinate algebra, whereas the other \emph{notices} a pole--polar configuration and finishes in three lines \citep{chi1981categorization}; one expands a triangular double integral through nested 1D substitutions, whereas the other immediately \emph{notices} a 2D simplex Dirichlet symmetry $a!b!c!/(a+b+c+2)!$. Coaching a gifted student is rarely about re-teaching basic definitions from scratch. Instead, a brief cue points out \emph{which hidden mathematical structure to notice}, enabling the student to call a more canonical method it already knows---collapsing search effort and producing cleaner solutions at unchanged accuracy.

As modern reasoning models spend hundreds to tens of thousands of internal thinking tokens per query \citep{deepseek2025r1,snell2024scaling,chen2024overthinking}, evaluating pedagogy solely through accuracy overlooks the highest-leverage regime of capable agents. When a teacher intervenes only upon errors, the strongest students---whose rich prior knowledge amplifies sparse structural cues the most---receive no coaching at all.

\begin{table}[tbp]
\centering
\caption{\textbf{The Gifted Education Framework for Capable Reasoning LLMs.} Sparse teaching progresses across three measurable levels of instructional value and closes the loop via differentiated instruction matched to both student and problem.}
\label{tab:taxonomy}
\scriptsize
\setlength{\tabcolsep}{3.6pt}
\renewcommand{\arraystretch}{1.16}
\begin{tabularx}{\textwidth}{@{} >{\raggedright\arraybackslash}p{2.35cm} >{\raggedright\arraybackslash}p{3.0cm} >{\raggedright\arraybackslash}p{3.4cm} >{\raggedright\arraybackslash}X @{}}
\toprule
\textbf{Pedagogical Layer} & \textbf{Human Math Coaching Analog} & \textbf{Formal Quantity} & \textbf{Four-Model Empirical Result (4,000 Responses)} \\
\midrule
\textbf{Level 1: Remediation} \newline (\emph{Wrong $\to$ Right}) &
  Fixing conceptual gaps and careless slips on missed exam items. &
  Paired accuracy gain $\Delta A_{\mathrm{remed}}$ separated from truncation ($\Delta A_{\mathrm{comp}}=0$). &
  Nearly saturated across 90--100\% baselines (\Hydrogen{} 100\%, \Terra{} 99--100\%, \Qwen{} 98--100\%, \Luna{} 90--95\%; \Cref{sec:accuracy}). \\
\addlinespace[2pt]
\textbf{Level 2: Efficiency} \newline (\emph{Right $\to$ Faster}) &
  Two 150/150 students: solving cleanly in 5 minutes vs.\ 20 minutes. &
  Paired savings $\mathrm{Sav}^{(r)}$ on matched both-correct pairs $\mathcal{P}_{m,b}^{11}$. &
  \Bthree{}/\Bfour{} cut generation \textbf{22.7--49.4\%}, latency \textbf{22.5--43.1\%}, prose \textbf{11.3--24.9\%}, and 5:1 API cost \textbf{19.8--39.6\%} across an 11.2$\times$ verbosity range (\Cref{sec:main_efficiency}). \\
\addlinespace[2pt]
\textbf{Level 3: Insight} \newline (\emph{``Noticing''}) &
  Spotting a pole--polar invariant or 2D simplex symmetry instead of brute force. &
  Canonical strategy shift $\Delta \Pi_m(b)$ and scope-alignment transitions. &
  \textbf{83/83} Markov-primary \TopicWait{} solutions switch to overlap martingales (100\% on \Luna{}/\Terra{}); under-scoped 1D rules misdirect 2D \TopicBeta{} \texttt{L5} on all four models (\Cref{sec:mechanism,sec:heterogeneity}). \\
\addlinespace[2pt]
\textbf{Closing Loop: Differentiated} \newline (\emph{Tailored}) &
  Avoiding both distracting half-hints and redundant lectures; coaching to the student. &
  Out-of-sample adaptive tier choice $b^*(m,g) \in \{0,\dots,4\}$ (Form~A $\leftrightarrow$ Form~B). &
  Strictly Pareto-dominates every uniform tier on all four models: net total savings \textbf{14.9--39.2\%} (\Terra{} \textbf{35.4\%} at 5:1 pricing) with \textbf{27--68\%} less lesson overhead (\Cref{sec:adaptive}). \\
\bottomrule
\end{tabularx}
\end{table}

\paragraph{Three Levels of Teaching Value and a Differentiated Closing Loop.}
Viewing LLM pedagogy through gifted education organizes sparse teaching into three progressive levels, completed by a fourth unifying principle (\Cref{tab:taxonomy}):
\begin{enumerate}[leftmargin=1.5em,itemsep=3pt,topsep=3pt]
  \item \textbf{Level~1 --- Remediation (\emph{Wrong $\to$ Right}):} Turning incorrect solutions into correct ones (cleanly separated from truncation relief under tight token limits).
  \item \textbf{Level~2 --- Efficiency (\emph{Right $\to$ Faster \& Cleaner}):} Compressing internal reasoning compute, wall-clock latency, and written verbosity on problems the student \emph{already solves correctly}, without explicit brevity prompts.
  \item \textbf{Level~3 --- Structural Insight (\emph{``Noticing''}):} Helping a capable student recognize an easily overlooked mathematical structure and spontaneously invoke a direct canonical shortcut---converting 7-state absorbing Markov systems into two-line overlap-sum martingales, or invoking 2D Dirichlet simplex symmetries directly.
  \item \textbf{Closing the Loop --- Differentiated Instruction (\emph{Tailored to Student \& Task}):} Structural cues are a double-edged sword. \emph{Too little} (under-scoped) guidance actively interferes by pulling a capable student off a stronger method it already knows; \emph{too much} (over-scoped) guidance imposes expertise-reversal redundancy and prompt-token overhead. Dynamically matching lesson granularity to both student and problem type captures the upside while avoiding both hazards.
\end{enumerate}

\paragraph{Study Overview.}
We test this framework on a procedurally generated, dual-verified benchmark of 200 mathematics problems spanning four domains---\TopicWait{} (pattern waiting times), \TopicPack{} (grouped capacity packing), \TopicRook{} (forbidden-position matching via rook polynomials), and \TopicBeta{} (Beta and 2D simplex definite integrals)---stratified across five structural levels (\texttt{L1}--\texttt{L5}) and split into two balanced, disjoint halves (Form~A and Form~B). We evaluate four frontier reasoning models from three provider families---\Hydrogen{}, \Luna{}, \Terra{}, and \Qwen{}---across five cumulative lesson tiers (\Bzero{}--\Bfour{}, 4,000 single-turn responses with zero truncations). Together, these four models span an \textbf{11.2$\times$ baseline verbosity spectrum} (478 to 5,371 generated tokens/problem) and confirm every stage of \Cref{tab:taxonomy} across distinct model architectures.

\section{Formal Framework: Teaching Value, Noticing, and Communication Leverage}
\label{sec:framework}

We formalize paired within-model teaching evaluation across the three levels of \Cref{tab:taxonomy} and derive simple conditions governing single-turn, cost-weighted, and amortized efficiency.

\subsection{Paired Outcomes Across Remediation, Efficiency, and Structural Insight}

Fix a student model $m$ under a fixed decoding configuration, a problem bank $\mathcal{X}$, and a cumulative sequence of sparse lessons $L_0 \subset L_1 \subset \cdots \subset L_K$, where $L_0 = \emptyset$ is the question-alone baseline. Each single-turn evaluation on problem $x \in \mathcal{X}$ at tier $b \in \{0,\dots,K\}$ yields an outcome tuple
\begin{equation}
  O_m(x,b) = \big(C_m(x,b),\, A_m(x,b),\, S_m(x,b),\, R_m(x,b),\, \pi_m(x,b)\big),
\end{equation}
where $C_m(x,b) \in \{0,1\}$ indicates normal completion with a concluded answer, $A_m(x,b) \in \{0,1\}$ indicates exact correctness ($A_m(x,b)=0$ whenever $C_m(x,b)=0$), $S_m(x,b) \in \{0,1,2\}$ grades visible mathematical setup (0: invalid; 1: partial; 2: complete justification),
\begin{equation}
  R_m(x,b) = \big(T^{\mathrm{prm}},\, T^{\mathrm{think}},\, T^{\mathrm{vis}},\, T^{\mathrm{gen}},\, T^{\mathrm{tot}},\, L^{\mathrm{char}},\, \tau^{\mathrm{lat}}\big)
\end{equation}
records prompt tokens $T^{\mathrm{prm}}$, internal reasoning tokens $T^{\mathrm{think}}$, visible output tokens $T^{\mathrm{vis}} = T^{\mathrm{gen}} - T^{\mathrm{think}}$, total generated tokens $T^{\mathrm{gen}}$, total billed tokens $T^{\mathrm{tot}} = T^{\mathrm{prm}} + T^{\mathrm{gen}}$, visible character count $L^{\mathrm{char}}$, and wall-clock latency $\tau^{\mathrm{lat}}$, and $\pi_m(x,b) \in \Pi(x)$ denotes the primary mathematical strategy used in the derivation.

\begin{definition}[Level~1: Remediation vs.\ Completion Reliability]
\label{def:decomp}
For student $m$ and tier $b \ge 1$ over $N = |\mathcal{X}|$ paired problems, partitioning $\mathcal{X}$ by joint completion $(C_m(x,0), C_m(x,b))$ yields the exact decomposition
\begin{equation}
  \Delta A_m(b) \;\triangleq\; \frac{1}{N}\sum_{x \in \mathcal{X}} \big(A_m(x,b) - A_m(x,0)\big)
  \;=\; \underbrace{\frac{n_{01}^{\mathrm{cc}} - n_{10}^{\mathrm{cc}}}{N}}_{\Delta A_{\mathrm{remed}}\text{ (remediation)}}
  \;+\; \underbrace{\frac{n_{\bullet 1}^{\mathrm{nc}} - n_{1\bullet}^{\mathrm{cn}}}{N}}_{\Delta A_{\mathrm{comp}}\text{ (completion reliability)}},
\end{equation}
where $n_{01}^{\mathrm{cc}}$ and $n_{10}^{\mathrm{cc}}$ count wrong-to-right and right-to-wrong transitions among both-completed pairs ($C_m(x,0)=C_m(x,b)=1$), $n_{\bullet 1}^{\mathrm{nc}}$ counts truncated baseline attempts converted into completed correct solutions, and $n_{1\bullet}^{\mathrm{cn}}$ counts the reverse.
\end{definition}

Using generous output ceilings eliminates truncation ($C_m(x,0)=C_m(x,b)=1$ for all $x$), ensuring $\Delta A_{\mathrm{comp}}=0$ so horizon limits never masquerade as mathematical learning. Conditioning on already-correct items then cleanly isolates Levels~2 and~3:

\begin{definition}[Levels~2 \& 3: High-Achiever Efficiency and Structural Noticing Shift]
\label{def:efficiency}
Let $\mathcal{P}_{m,b}^{11} = \{x \in \mathcal{X} : C_m(x,0)=C_m(x,b)=1,\; A_m(x,0)=A_m(x,b)=1\}$ denote the matched both-correct subset.
\begin{enumerate}[leftmargin=1.5em,itemsep=2pt,topsep=2pt]
  \item \textbf{Level~2 (Efficiency):} For any resource $r \in R_m$, the aggregate and median paired savings rates are
  \begin{equation}
    \mathrm{Sav}_{\mathrm{agg}}^{(r)}(m,b) = 1 - \frac{\sum_{x \in \mathcal{P}_{m,b}^{11}} r_m(x,b)}{\sum_{x \in \mathcal{P}_{m,b}^{11}} r_m(x,0)},
    \qquad
    \mathrm{Sav}_{\mathrm{med}}^{(r)}(m,b) = \operatorname{median}_{x \in \mathcal{P}_{m,b}^{11}} \left(1 - \frac{r_m(x,b)}{r_m(x,0)}\right).
  \end{equation}
  \item \textbf{Level~3 (Structural Insight):} On any problem family $\mathcal{S} \subseteq \mathcal{P}_{m,b}^{11}$ admitting a canonical structural shortcut $\pi^*$, the \emph{strategy re-prioritization rate} is
  \begin{equation}
    \Delta \Pi_m(b;\mathcal{S}) \;=\; \frac{1}{|\mathcal{S}|}\sum_{x \in \mathcal{S}} \Big(\mathbb{I}[\pi_m(x,b)=\pi^*] - \mathbb{I}[\pi_m(x,0)=\pi^*]\Big).
  \end{equation}
  Here $\Delta \Pi_m > 0$ captures constructive noticing (e.g., Markov linear system $\to$ overlap martingale), whereas $\Delta \Pi_m < 0$ captures \emph{scope-mismatch misdirection} (e.g., abandoning a known 2D Dirichlet identity for nested 1D integration under a 1D-only hint).
\end{enumerate}
\end{definition}

\subsection{Communication Leverage, Cost Weighting, and Amortization}

In single-turn ICL, each query incurs prompt overhead $\Delta T^{\mathrm{prm}}(x,b) = T^{\mathrm{prm}}(x,b) - T^{\mathrm{prm}}(x,0) > 0$ while saving $\Delta T^{\mathrm{gen}}(x,b) = T^{\mathrm{gen}}(x,0) - T^{\mathrm{gen}}(x,b)$ generated tokens. Let $\overline{\Delta T^{\mathrm{prm}}}(b)$ and $\overline{\Delta T^{\mathrm{gen}}}(b)$ denote averages over $\mathcal{P}_{m,b}^{11}$.

\begin{definition}[Communication Leverage and Cost-Weighted Expenditure]
\label{def:leverage}
The \emph{single-turn communication leverage} of lesson $b \ge 1$ is the generated tokens saved per lesson prompt token invested:
\begin{equation}
  \Lambda_1(b) \;\triangleq\; \frac{\overline{\Delta T^{\mathrm{gen}}}(b)}{\overline{\Delta T^{\mathrm{prm}}}(b)}.
\end{equation}
Under an output-to-input token price ratio $\alpha = c_{\mathrm{out}}/c_{\mathrm{in}} \ge 1$ (e.g., $\alpha = 5$ on both \Luna{} and \Terra{}), cost-weighted expenditure is $\mathrm{Cost}_\alpha(x,b) = T^{\mathrm{prm}}(x,b) + \alpha\, T^{\mathrm{gen}}(x,b)$.
\end{definition}

When a lesson is transmitted once and reused across $M \ge 1$ queries with residual per-query prompt or cache cost fraction $\gamma \in [0,1]$ ($\gamma = 1$ for uncached single-turn ICL; $\gamma \in [0.05, 0.10]$ for standard 90--95\% prompt caching; $\gamma = 0$ for one-shot amortized memory), expected net weighted savings per problem are
\begin{equation}
  \overline{\mathrm{NetSave}}_{M,\alpha,\gamma}(b)
  \;=\; \alpha\,\overline{\Delta T^{\mathrm{gen}}}(b) - \left(\gamma + \frac{1-\gamma}{M}\right)\overline{\Delta T^{\mathrm{prm}}}(b).
\end{equation}

\begin{proposition}[Break-Even Horizon and Concise-Lesson Dominance]
\label{prop:amort}
Let $\overline{\Delta T^{\mathrm{prm}}}(b) > 0$, $\alpha \ge 1$, and $\gamma \in [0,1]$. Then:
\begin{enumerate}[leftmargin=1.5em,itemsep=2pt,topsep=2pt]
  \item \textbf{Single-turn break-even ($\gamma=1$):} Lesson $b$ yields strictly positive net savings iff $\alpha\,\Lambda_1(b) > 1$ (for unweighted total tokens, $\Lambda_1(b) > 1$).
  \item \textbf{Amortized break-even ($M \ge 1$):} Whenever $\alpha\,\Lambda_1(b) > \gamma$, lesson $b$ yields positive cumulative net savings for all $M > M^*(b;\alpha,\gamma) = (1-\gamma)/(\alpha\,\Lambda_1(b) - \gamma)$. In particular, unweighted one-shot communication ($\alpha=1,\gamma=0$) breaks even at $M^* = 1/\Lambda_1(b)$.
  \item \textbf{Concise-lesson dominance:} If a longer lesson $b'$ has $\overline{\Delta T^{\mathrm{prm}}}(b') > \overline{\Delta T^{\mathrm{prm}}}(b)$ and $\overline{\Delta T^{\mathrm{gen}}}(b') \le \overline{\Delta T^{\mathrm{gen}}}(b)$, then $\overline{\mathrm{NetSave}}_{M,\alpha,\gamma}(b) > \overline{\mathrm{NetSave}}_{M,\alpha,\gamma}(b')$ strictly for all $\alpha \ge 1$, $\gamma \in [0,1]$, and $M \ge 1$.
\end{enumerate}
\end{proposition}
\begin{proof}
Part~(1) sets $\gamma=1$ in $\overline{\mathrm{NetSave}}_{M,\alpha,\gamma}(b)>0$. Part~(2) rearranges $\alpha\,\Lambda_1(b) > \gamma + (1-\gamma)/M$. Part~(3) follows since $\gamma + (1-\gamma)/M > 0$ for all $\gamma \in [0,1]$ and $M \ge 1$, making the difference $\alpha(\overline{\Delta T^{\mathrm{gen}}}(b)-\overline{\Delta T^{\mathrm{gen}}}(b')) + (\gamma+(1-\gamma)/M)(\overline{\Delta T^{\mathrm{prm}}}(b')-\overline{\Delta T^{\mathrm{prm}}}(b))$ strictly positive.
\end{proof}

\subsection{Conceptual Bridge: Differentiated External Cheat Sheets}
\label{sec:memory_concept}

Single-turn ICL ($\gamma=1$) isolates immediate instructional leverage cleanly, while human gifted education points naturally to a non-parametric mechanism for persistent multi-task learning without parameter fine-tuning. Freezing model weights $\theta$, a student can maintain a bounded, self-curated cheat sheet $M_t$ updated from sparse teacher cues $m_t$:
\begin{equation}
  \theta_{t+1} = \theta_t, \qquad
  M_{t+1} = U_\theta(M_t, x_t, y_t, m_t), \qquad
  y_s = F_\theta\!\big(x_s, R_\theta(x_s, M_{t+1})\big),
  \label{eq:external_memory}
\end{equation}
where $U_\theta$ compresses teacher feedback into a personalized structural index and $R_\theta$ retrieves the relevant entry for future problems $x_s$ after the teacher leaves. One-time coaching thus amortizes over $M \gg 1$ tasks (\Cref{prop:amort}, Part~2); we revisit this design in \Cref{sec:discussion}.

\section{Experimental Setup}
\label{sec:protocol}

\subsection{Procedural Mathematics Benchmark and Cumulative Sparse Lessons}

To eliminate benchmark contamination and ensure exact ground truth, we procedurally construct 200 Chinese-language mathematics problems with unique positive integer answers, each independently verified by two distinct exact algorithms (rational or integer arithmetic). The benchmark spans 4 structured domains $\times$ 5 complexity levels (\texttt{L1}--\texttt{L5}) $\times$ 10 instances per cell, partitioned a priori into two balanced, disjoint halves: \textbf{Form~A} (100 items) and \textbf{Form~B} (100 items). \Cref{tab:bank} summarizes the topics, structural progressions, dual verifiers, and added lesson lengths.

\begin{table}[tbp]
\centering
\caption{\textbf{Overview of the 200-problem procedural mathematics benchmark and cumulative sparse lessons.} Each topic spans 5 levels (\texttt{L1}--\texttt{L5}) $\times$ 10 variants (5 Form~A, 5 Form~B) = 50 items. Added prompt tokens ($\Delta T^{\mathrm{prm}}$ over \Bzero{}) are exact means for \Hydrogen{} (H), \Luna{}/\Terra{} (L,T; shared tokenizer), and \Qwen{} (Q).}
\label{tab:bank}
\scriptsize
\setlength{\tabcolsep}{3.3pt}
\renewcommand{\arraystretch}{1.14}
\begin{tabularx}{\textwidth}{@{}l >{\raggedright\arraybackslash}p{3.15cm} >{\raggedright\arraybackslash}X cccc@{}}
\toprule
\textbf{Topic} & \textbf{L1 $\to$ L5 Structural Progression} & \textbf{Dual Independent Verifiers} & \multicolumn{4}{c}{\textbf{Added Prompt Tok. (H / L,T / Q)}} \\
\cmidrule(l){4-7}
& & & \Bone{} & \Btwo{} & \Bthree{} & \Bfour{} \\
\midrule
\TopicWait{} &
  L1--L3: uniform empty-start; L4: non-empty history $h$; L5: non-uniform alphabet + $h$. &
  Conway/martingale overlap credit sum \citep{li1980martingale} vs.\ exact rational Gaussian elimination on the prefix-state absorbing chain. &
  117/140/114 & 203/242/201 & 380/437/374 & 511/576/497 \\
\addlinespace[2pt]
\TopicPack{} &
  L1: single pool; L2: full merge vs.\ split; L3: fixed sub-pools; L4--L5: constrained disjoint pair merges ($\le 1$ or $\le 3$). &
  Exhaustive disjoint-pair enumeration vs.\ exact bitmask dynamic programming over slack sums $(-x_u \bmod C) + (-x_v \bmod C) \ge C$. &
  75/92/74 & 133/154/131 & 292/329/284 & 366/416/355 \\
\addlinespace[2pt]
\TopicRook{} &
  L1--L2: row/diagonal boards; L3--L4: disjoint + overlapping ($t=0$); L5: $8\times 8$ boards with exact $t \in \{1,2\}$ hits. &
  Rook-polynomial generalized inclusion--exclusion \citep{riordan1958introduction} vs.\ exhaustive enumeration over all $n!$ permutations. &
  122/132/120 & 204/215/204 & 332/348/325 & 457/484/447 \\
\addlinespace[2pt]
\TopicBeta{} &
  L1: $\int_0^1 x^a(1-x)^b dx$; L2: affine $[a,b]$; L3: $x^p$ or $\int_0^\infty$; L4: Beta moments; L5: 2D simplex Dirichlet integral. &
  Closed-form Beta/Dirichlet factorial identities vs.\ exact rational binomial / iterated multinomial expansion. &
  92/99/84 & 156/164/150 & 281/279/265 & 421/426/400 \\
\midrule
\textbf{Mean} & \textbf{200 items (100 Form A, 100 Form B)} & \textbf{100\% exact rational/integer verification} &
  \textbf{102/116/98} & \textbf{174/194/172} & \textbf{321/348/312} & \textbf{439/476/425} \\
\bottomrule
\end{tabularx}
\end{table}

\paragraph{Cumulative Sparse Curriculum (\Bzero{}--\Bfour{}).}
Every query opens with an identical instruction permitting \emph{any} valid mathematical method and imposing \emph{no} format or brevity constraint: \emph{``This is an independent mathematics test. You may choose any valid method. Provide a definite exact integer answer and a brief key justification. No fixed format is required.''} Four cumulative sparse lessons are prepended per topic (full translations in \Cref{app:lessons}):
\begin{itemize}[leftmargin=1.5em,itemsep=1.5pt,topsep=2pt]
  \item \Bzero{}: Problem alone (mean prompt 149.4 tokens on \Hydrogen{}, 135.4 on \Luna{} and \Terra{}, and 171.5 on \Qwen{}).
  \item \Bone{} (\emph{Concept}, $+98$--$116$ tokens): Core structural definition and primary theorem.
  \item \Btwo{} (\emph{+Worked Example}, $+172$--$194$ tokens): Adds a single concrete worked example.
  \item \Bthree{} (\emph{+Structural Variants}, $+312$--$348$ tokens): Adds key structural extensions---history-credit subtraction and non-uniform alphabets (\TopicWait{}), slack-sum pairing and DP (\TopicPack{}), block factorization and deletion--contraction (\TopicRook{}), and $x^p$/semi-infinite substitutions plus moment ratios (\TopicBeta{}).
  \item \Bfour{} (\emph{+Pitfalls \& Extensions}, $+425$--$476$ tokens): Adds edge-case checklists alongside two higher-order formulas---the 2D simplex Dirichlet identity (\TopicBeta{}) and exact $t$-hit inclusion--exclusion (\TopicRook{}).
\end{itemize}
Two intentional structural scope boundaries sit inside this sequence: \TopicWait{} \texttt{L4}--\texttt{L5} (non-empty history) enters lesson scope at \Bthree{}, and \TopicBeta{} \texttt{L5} (2D simplex double integrals) enters scope at \Bfour{}. These boundaries provide a direct causal test of lesson--scope alignment across models.

\subsection{Models, Zero-Truncation Protocol, and Evaluation}

Because gifted-education gains measure how sparse guidance reshapes a student relative to its own baseline, we evaluate four commercial reasoning models from three provider families within-model under generous model-specific output limits:
\begin{itemize}[leftmargin=1.5em,itemsep=1.5pt,topsep=2pt]
  \item \textbf{\Hydrogen{}} (Google Vertex AI): high thinking effort, 65,536-token output ceiling.
  \item \textbf{\Luna{}} (OpenAI Responses API): high reasoning effort, 32,768-token output ceiling; published pricing \$0.10/M input, \$0.01/M cached ($\gamma=0.10$), \$0.50/M output ($\alpha=5$).
  \item \textbf{\Terra{}} (OpenAI Responses API): high reasoning effort, 32,768-token output ceiling; published pricing \$1.00/M input, \$0.05/M cached ($\gamma=0.05$), \$5.00/M output ($\alpha=5$).
  \item \textbf{\Qwen{}} (Alibaba DashScope): thinking enabled, temperature~0, 32,768-token visible output ceiling (reasoning tokens reported separately).
\end{itemize}
Across all $4 \times 200 \times 5 = 4{,}000$ single-turn calls, every response completed cleanly with \textbf{zero truncations} ($\Delta A_{\mathrm{comp}}=0$). To respect valid alternative derivations (e.g., Markov chains vs.\ overlap sums), responses were evaluated free-form against exact symbolic answers under a step-aware rubric separating conclusion correctness from mathematical justification, with lesson tier and token counts concealed during grading. Statistical tests use two-sided paired Wilcoxon signed-rank tests and 10,000-resample paired percentile bootstraps.

\section{Empirical Results}
\label{sec:results}

We present our findings along the four-stage gifted-education progression of \Cref{tab:taxonomy}: Level~1 remediation (\Cref{sec:accuracy}), Level~2 efficiency (\Cref{sec:main_efficiency}), Level~3 structural insight (\Cref{sec:mechanism}), the two-sided hazard of under-scoped interference vs.\ over-scoped redundancy (\Cref{sec:heterogeneity}), and the closing loop of differentiated adaptive instruction (\Cref{sec:adaptive}).

\subsection{Level~1 (Remediation): Near-Ceiling Accuracy Across Models}
\label{sec:accuracy}

\Cref{tab:overall} summarizes aggregate accuracy, complete-setup counts, token usage, and wall-clock latency across all 4,000 responses. Under zero truncations, baseline accuracy is already saturated or near-saturated across the cohort: \Hydrogen{} achieves a flat \textbf{200/200 (100.0\%)} with full mathematical justification at every tier \Bzero{}--\Bfour{}; \Terra{} moves from \textbf{198/200 (99.0\%)} at \Bzero{}/\Bone{} to a perfect \textbf{200/200 (100.0\%)} with complete setups across \Btwo{}--\Bfour{}; \Qwen{} moves from \textbf{196/200 (98.0\%)} at \Bzero{} to \textbf{200/200 (100.0\%)} at \Bfour{}; and \Luna{} rises from \textbf{180/200 (90.0\%)} at \Bzero{} to a peak of \textbf{190/200 (95.0\%)} at \Bthree{} before dipping to \textbf{185/200 (92.5\%)} at \Bfour{}.

\begin{table}[tbp]
\centering
\caption{\textbf{Aggregate performance across all 200 problems per lesson tier (\Bzero{}--\Bfour{}) for all four reasoning models (4,000 responses total).} Zero truncations occurred across all 4,000 calls. Token and latency columns report exact means over $N=200$ items; Setup counts items with complete mathematical justification.}
\label{tab:overall}
\footnotesize
\setlength{\tabcolsep}{3.1pt}
\renewcommand{\arraystretch}{1.09}
\begin{tabular}{@{}l c c c c r r r r r r@{}}
\toprule
\textbf{Model} & \textbf{Tier} & \textbf{Acc.} & \textbf{Setup} & \textbf{Trunc.} & \textbf{Prompt} & \textbf{Think} & \textbf{Visible} & \textbf{Gen.} & \textbf{Total} & \textbf{Lat. (s)} \\
\midrule
\multirow{5}{*}{\Hydrogen{}}
  & \Bzero{} & 200/200 (100.0\%) & 200 & 0 & 149.4 & 1,946.1 & 461.0 & 2,407.2 & 2,556.6 & 15.6 \\
  & \Bone{}  & 200/200 (100.0\%) & 200 & 0 & 250.9 & 1,728.1 & 379.8 & 2,107.9 & 2,358.8 & 14.2 \\
  & \Btwo{}  & 200/200 (100.0\%) & 200 & 0 & 323.4 & 1,664.2 & 394.7 & 2,058.9 & 2,382.3 & 13.3 \\
  & \Bthree{}& 200/200 (100.0\%) & 200 & 0 & 470.7 & 1,500.5 & 360.1 & 1,860.6 & 2,331.3 & 12.1 \\
  & \Bfour{} & 200/200 (100.0\%) & 200 & 0 & 588.2 & 1,517.5 & 359.6 & 1,877.0 & 2,465.2 & 13.1 \\
\midrule
\multirow{5}{*}{\Luna{}}
  & \Bzero{} & 180/200 (90.0\%)  & 178 & 0 & 135.4 &   909.4 & 151.6 & 1,061.0 & 1,196.4 &  8.0 \\
  & \Bone{}  & 187/200 (93.5\%)  & 185 & 0 & 251.1 &   778.7 & 133.8 &   912.5 & 1,163.6 &  6.8 \\
  & \Btwo{}  & 189/200 (94.5\%)  & 191 & 0 & 329.1 &   730.4 & 130.7 &   861.1 & 1,190.3 &  6.5 \\
  & \Bthree{}& 190/200 (95.0\%)  & 191 & 0 & 483.6 &   488.6 & 117.9 &   606.5 & 1,090.1 &  4.9 \\
  & \Bfour{} & 185/200 (92.5\%)  & 188 & 0 & 610.9 &   452.9 & 116.4 &   569.3 & 1,180.1 &  4.7 \\
\midrule
\multirow{5}{*}{\Terra{}}
  & \Bzero{} & 198/200 (99.0\%)  & 197 & 0 & 135.4 &   361.6 & 116.1 &   477.7 &   613.1 &  7.4 \\
  & \Bone{}  & 198/200 (99.0\%)  & 198 & 0 & 251.1 &   221.1 &  98.3 &   319.5 &   570.6 &  5.3 \\
  & \Btwo{}  & 200/200 (100.0\%) & 200 & 0 & 329.1 &   224.1 & 101.1 &   325.2 &   654.3 &  5.4 \\
  & \Bthree{}& 200/200 (100.0\%) & 200 & 0 & 483.6 &   169.4 &  94.1 &   263.5 &   747.1 &  4.5 \\
  & \Bfour{} & 200/200 (100.0\%) & 200 & 0 & 610.9 &   162.5 &  94.3 &   256.8 &   867.6 &  4.4 \\
\midrule
\multirow{5}{*}{\Qwen{}}
  & \Bzero{} & 196/200 (98.0\%)  & 198 & 0 & 171.5 & 5,153.8 & 217.5 & 5,371.4 & 5,542.9 & 52.2 \\
  & \Bone{}  & 199/200 (99.5\%)  & 199 & 0 & 269.5 & 3,904.2 & 204.2 & 4,108.4 & 4,377.9 & 40.6 \\
  & \Btwo{}  & 198/200 (99.0\%)  & 199 & 0 & 343.0 & 4,260.8 & 205.9 & 4,466.7 & 4,809.7 & 45.0 \\
  & \Bthree{}& 199/200 (99.5\%)  & 199 & 0 & 483.5 & 2,994.7 & 196.1 & 3,190.8 & 3,674.3 & 31.2 \\
  & \Bfour{} & 200/200 (100.0\%) & 199 & 0 & 596.3 & 3,005.6 & 190.0 & 3,195.6 & 3,791.8 & 31.2 \\
\bottomrule
\end{tabular}
\end{table}

Item-level inspection confirms that Level~1 remediation is largely exhausted across all four students. On \Terra{} (both \Bzero{} misses) and \Qwen{} (3 of 4 \Bzero{} misses), baseline errors stem from a phrasing sensitivity in single-pool \texttt{pack-1} items that lessons immediately clarify; excluding those 10 items, \Terra{} sits at a strict \textbf{190/190 (100.0\%)} at both \Bzero{} and \Btwo{}--\Bfour{}, with only two isolated rook-coefficient arithmetic slips at \Bone{}. Even on \Luna{}, accuracy improvements are modest and non-monotonic (17 wrong-to-right vs.\ 7 right-to-wrong at \Bthree{}, exact sign $p=0.064$; 18 vs.\ 13 at \Bfour{}, $p=0.473$), with gains on \texttt{pack-1} and \texttt{pack-4} offset by arithmetic slips on dense $8\times 8$ \TopicRook{} boards. Evaluated by accuracy alone, sparse teaching looks almost redundant; yet looking one level deeper reveals massive, consistent gains on the very problems these models already solve.

\subsection{Level~2 (Efficiency): Compute, Latency, and Conciseness Across an \texorpdfstring{11.2$\times$}{11.2x} Spectrum}
\label{sec:main_efficiency}

\begin{figure}[tbp]
  \centering
  \includegraphics[width=\textwidth]{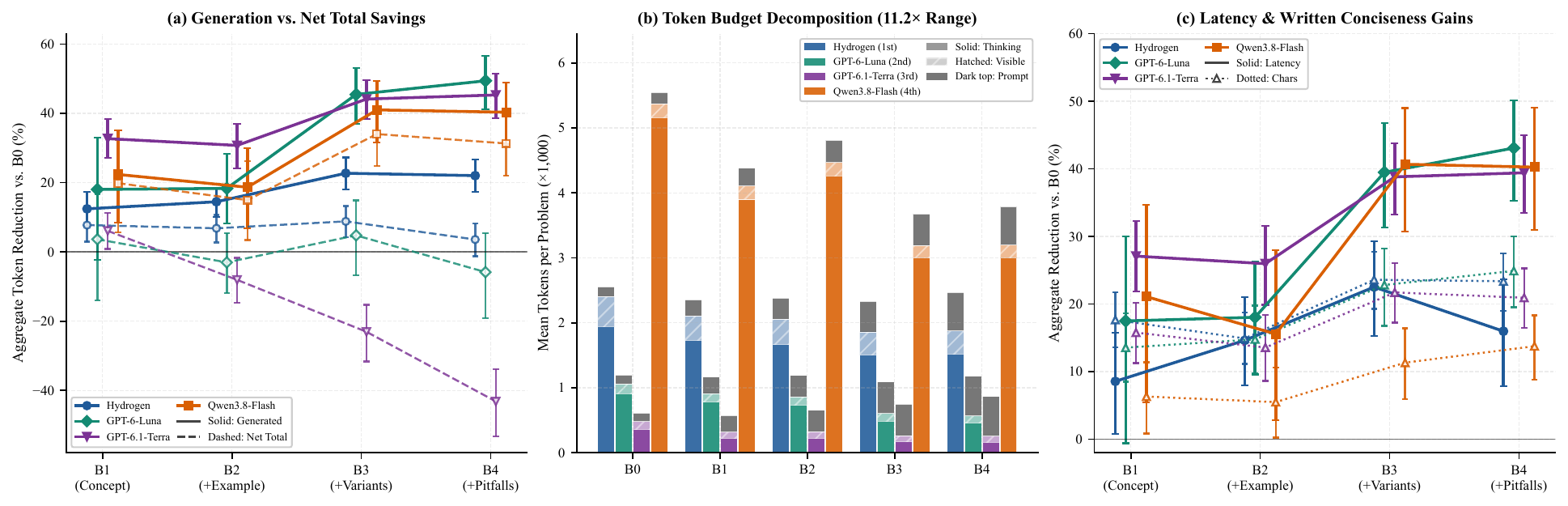}
  \caption{\textbf{Level~2 efficiency gains across cumulative sparse lesson tiers (\Bzero{}--\Bfour{}) for all four reasoning models.} \textbf{(a)}~Aggregate generated-token (solid) and net total-token (dashed) savings vs.\ \Bzero{} with 95\% paired bootstrap CIs on both-correct items. The four models empirically straddle the unweighted single-turn break-even ($\Lambda_1 = 1$): \Bthree{} maximizes unweighted net savings on \Hydrogen{}, \Luna{}, and \Qwen{}, while ultra-compact \Terra{} peaks unweighted at \Bone{} ($+6.07\%$) yet cuts generation by $44.1$--$45.3\%$ ($27.8\%$ actual API dollar cost) at \Bthree{}/\Bfour{}. \textbf{(b)}~Mean per-item token composition across all 200 problems, highlighting the $11.2\times$ baseline verbosity spectrum. \textbf{(c)}~Wall-clock latency and visible character-count reductions.}
  \label{fig:fig1}
\end{figure}

\Cref{tab:paired_main} and \Cref{fig:fig1} report matched paired efficiency strictly over both-correct pairs $\mathcal{P}_{m,b}^{11}$ ($n=200$ for \Hydrogen{}, $167$--$176$ for \Luna{}, $196$--$198$ for \Terra{}, and $194$--$196$ for \Qwen{}). Without a single word instructing the student to be concise, every lesson tier \Bone{}--\Bfour{} produces highly statistically significant cuts in generated tokens, internal thinking, visible prose length, and wall-clock latency across all four models.

\begin{table}[tbp]
\centering
\caption{\textbf{Matched both-correct paired efficiency gains (\Bone{}--\Bfour{} vs.\ \Bzero{}) across all four reasoning models.} Positive percentages indicate reductions (savings). Generated-token 95\% CIs use 10,000 paired percentile bootstrap resamples; $p$-values are two-sided paired Wilcoxon signed-rank tests on generated tokens. $\Lambda_1 = \overline{\Delta T^{\mathrm{gen}}}/\overline{\Delta T^{\mathrm{prm}}}$ is single-turn communication leverage.}
\label{tab:paired_main}
\scriptsize
\setlength{\tabcolsep}{3.0pt}
\renewcommand{\arraystretch}{1.10}
\begin{tabular}{@{}l c c c c r r r r@{}}
\toprule
\textbf{Model} & \textbf{Tier ($n$)} & \textbf{Gen. Save [95\% CI]} & \textbf{Win / Loss} & \textbf{Wilcoxon $p$} & \textbf{Net Tot.} & \textbf{Chars} & \textbf{Lat.} & \textbf{$\Lambda_1$} \\
\midrule
\multirow{4}{*}{\Hydrogen{}}
  & \Bone{} (200)  & $+12.43\%$ $[+7.5, +17.4]$  & 146 / 54 & $5.09\times 10^{-11}$ & $+7.74\%$  & $+17.67\%$ & $+8.56\%$  & $2.95\times$ \\
  & \Btwo{} (200)  & $+14.47\%$ $[+10.2, +18.5]$ & 158 / 42 & $3.49\times 10^{-17}$ & $+6.82\%$  & $+14.91\%$ & $+14.63\%$ & $2.00\times$ \\
  & \Bthree{} (200)& $\mathbf{+22.71\%}$ $[+18.1, +27.3]$ & 155 / 45 & $1.72\times 10^{-17}$ & $\mathbf{+8.81\%}$ & $\mathbf{+23.60\%}$ & $\mathbf{+22.52\%}$ & $1.70\times$ \\
  & \Bfour{} (200) & $+22.02\%$ $[+17.3, +26.7]$ & 160 / 40 & $1.81\times 10^{-19}$ & $+3.57\%$  & $+23.38\%$ & $+15.98\%$ & $1.21\times$ \\
\midrule
\multirow{4}{*}{\Luna{}}
  & \Bone{} (170)  & $+18.03\%$ $[-2.7, +33.0]$  & 127 / 41 & $2.82\times 10^{-11}$ & $+3.64\%$  & $+13.55\%$ & $+17.50\%$ & $1.30\times$ \\
  & \Btwo{} (176)  & $+18.33\%$ $[+8.3, +28.2]$  & 132 / 44 & $1.23\times 10^{-9}$  & $-3.03\%$  & $+14.78\%$ & $+18.04\%$ & $0.84\times$ \\
  & \Bthree{} (173)& $+45.47\%$ $[+37.0, +53.2]$ & 137 / 35 & $4.48\times 10^{-17}$ & $\mathbf{+4.78\%}$ & $+22.82\%$ & $+39.49\%$ & $1.14\times$ \\
  & \Bfour{} (167) & $\mathbf{+49.40\%}$ $[+41.3, +56.4]$ & 140 / 26 & $1.05\times 10^{-18}$ & $-5.85\%$  & $\mathbf{+24.91\%}$ & $\mathbf{+43.08\%}$ & $0.88\times$ \\
\midrule
\multirow{4}{*}{\Terra{}}
  & \Bone{} (196)  & $+32.70\%$ $[+27.2, +38.2]$ & 156 / 40 & $1.25\times 10^{-19}$ & $\mathbf{+6.07\%}$ & $+15.78\%$ & $+27.09\%$ & $1.32\times$ \\
  & \Btwo{} (198)  & $+30.74\%$ $[+24.4, +37.2]$ & 150 / 46 & $6.11\times 10^{-16}$ & $-8.08\%$  & $+13.57\%$ & $+25.97\%$ & $0.75\times$ \\
  & \Bthree{} (198)& $+44.13\%$ $[+38.2, +49.8]$ & 164 / 30 & $2.28\times 10^{-23}$ & $-23.08\%$ & $\mathbf{+21.72\%}$ & $+38.82\%$ & $0.60\times$ \\
  & \Bfour{} (198) & $\mathbf{+45.31\%}$ $[+38.6, +51.7]$ & 176 / 21 & $9.36\times 10^{-28}$ & $-43.18\%$ & $+20.93\%$ & $\mathbf{+39.42\%}$ & $0.45\times$ \\
\midrule
\multirow{4}{*}{\Qwen{}}
  & \Bone{} (195)  & $+22.35\%$ $[+8.1, +35.0]$  & 124 / 71 & $7.87\times 10^{-7}$  & $+19.83\%$ & $+6.31\%$  & $+21.10\%$ & $\mathbf{11.95\times}$ \\
  & \Btwo{} (194)  & $+18.66\%$ $[+7.2, +29.9]$  & 124 / 70 & $1.61\times 10^{-5}$  & $+14.95\%$ & $+5.50\%$  & $+15.57\%$ & $5.77\times$ \\
  & \Bthree{} (195)& $\mathbf{+41.00\%}$ $[+31.8, +49.0]$ & 147 / 48 & $6.60\times 10^{-16}$ & $\mathbf{+34.02\%}$ & $+11.33\%$ & $\mathbf{+40.68\%}$ & $6.97\times$ \\
  & \Bfour{} (196) & $+40.33\%$ $[+31.3, +48.8]$ & 149 / 47 & $3.75\times 10^{-16}$ & $+31.31\%$ & $\mathbf{+13.77\%}$ & $+40.26\%$ & $5.04\times$ \\
\bottomrule
\end{tabular}
\end{table}

\paragraph{Straddling the Unweighted Break-Even Boundary (\Cref{prop:amort}).}
Our four models span an $11.2\times$ range in baseline reasoning length---from \Qwen{} (5,371 generated tokens/item) through \Hydrogen{} (2,407) and \Luna{} (1,061) down to ultra-compact \Terra{} (478)---directly illustrating \Cref{prop:amort} on both sides of $\Lambda_1 = 1$:
\begin{itemize}[leftmargin=1.5em,itemsep=2pt,topsep=2pt]
  \item \textbf{\Qwen{}} (\Bthree{}, $n=195$): Generation falls \textbf{41.00\%} (thinking $-42.33\%$, latency $-40.68\%$), cutting unweighted net total tokens by \textbf{34.02\%} ($\Lambda_1 = 6.97\times$; at \Bone{}, 98 added prompt tokens deliver \textbf{11.95$\times$} leverage).
  \item \textbf{\Hydrogen{}} (\Bthree{}, $n=200$): Generation falls \textbf{22.71\%} (thinking $-22.90\%$, characters $-23.60\%$, latency $-22.52\%$), cutting unweighted net total tokens by \textbf{8.81\%} ($\Lambda_1 = 1.70\times$).
  \item \textbf{\Luna{}} (\Bthree{}, $n=173$; \Bfour{}, $n=167$): At \Bthree{}, generation falls \textbf{45.47\%} (thinking $-50.22\%$, latency $-39.49\%$) with positive unweighted net total savings of \textbf{+4.78\%} ($\Lambda_1 = 1.14\times$). At \Bfour{}, generation drops \textbf{49.40\%} (latency $-43.08\%$), nudging unweighted total tokens slightly negative ($-5.85\%$, $\Lambda_1 = 0.88\times$) while cutting actual $\alpha=5$ API dollar cost by \textbf{37.02\%}.
  \item \textbf{\Terra{}} (\Bone{}, $n=196$; \Bthree{}/\Bfour{}, $n=198$): Even on a model averaging just 361.6 thinking tokens at \Bzero{}, a 116-token concept cue (\Bone{}) cuts generation by \textbf{32.70\%} (thinking $-38.72\%$, latency $-27.09\%$) and saves \textbf{+6.07\%} unweighted net total tokens ($\Lambda_1 = 1.32\times$). Expanding to \Bthree{}/\Bfour{} pushes generation savings to \textbf{44.13\% / 45.31\%} (thinking $-52.48\% / -54.11\%$, latency $-38.82\% / -39.42\%$, winning on 164/198 and 176/198 items). Because $+348$--$476$ prompt tokens rival \Terra{}'s entire 478-token baseline, single-turn unweighted total tokens cross negative ($\Lambda_1 = 0.60\times, 0.45\times$)---yet under \Terra{}'s \emph{actual} 5:1 output/input pricing, every tier \Bone{}--\Bfour{} slashes dollar API cost by \textbf{21.29\%--27.77\%} (\Bthree{}: \textbf{+27.77\%}).
\end{itemize}
Across all four models, adding pitfalls (\Bthree{} $\to$ \Bfour{}) never pays for its extra $+113$--$127$ prompt tokens: on \Hydrogen{} and \Qwen{}, \Bthree{} strictly dominates \Bfour{} by \Cref{prop:amort} (Part~3), and on \Terra{}, \Bthree{} outperforms \Bfour{} in actual API cost ($+27.77\%$ vs.\ $+23.77\%$).

\paragraph{Internal Thinking vs.\ Written Output and Stability Checks.}
At \Bthree{}, internal reasoning tokens account for \textbf{81.5\%} (\Hydrogen{}), \textbf{92.1\%} (\Luna{}), \textbf{89.7\%} (\Terra{}), and \textbf{99.0\%} (\Qwen{}) of saved generation (\Cref{fig:fig1}(b)). Although internal and visible savings correlate positively across items (Spearman $\rho = 0.31$--$0.64$, all $p < 10^{-5}$), they move in \textbf{opposite directions} on \textbf{28.5\%} (\Hydrogen{}), \textbf{26.0\%} (\Luna{}), \textbf{21.2\%} (\Terra{}), and \textbf{33.3\%} (\Qwen{}) of matched pairs (\Cref{fig:fig3}(f)), underscoring that ``thinking less'' and ``writing shorter'' are distinct empirical phenomena. Moreover, \Bthree{} generation savings are highly stable across disjoint item halves (Form~A vs.\ Form~B: $+22.89\%$ vs.\ $+22.55\%$ on \Hydrogen{}; $+44.39\%$ vs.\ $+46.53\%$ on \Luna{}; $+43.58\%$ vs.\ $+44.64\%$ on \Terra{}; $+45.79\%$ vs.\ $+36.24\%$ on \Qwen{}), survive top/bottom tail trimming of $k \in \{1,5,10\}$ extreme pairs (shifting by at most 1--4\,pp), and persist unchanged when excluding the 10 \texttt{pack-1} items ($+46.27\%$ on \Luna{}, $+42.02\%$ on 190/190-correct \Terra{}, $+38.65\%$ on \Qwen{}).

\subsection{Level~3 (Structural Insight): Universal Strategy Re-Prioritization (``Noticing'')}
\label{sec:mechanism}

\begin{figure}[tbp]
  \centering
  \includegraphics[width=\textwidth]{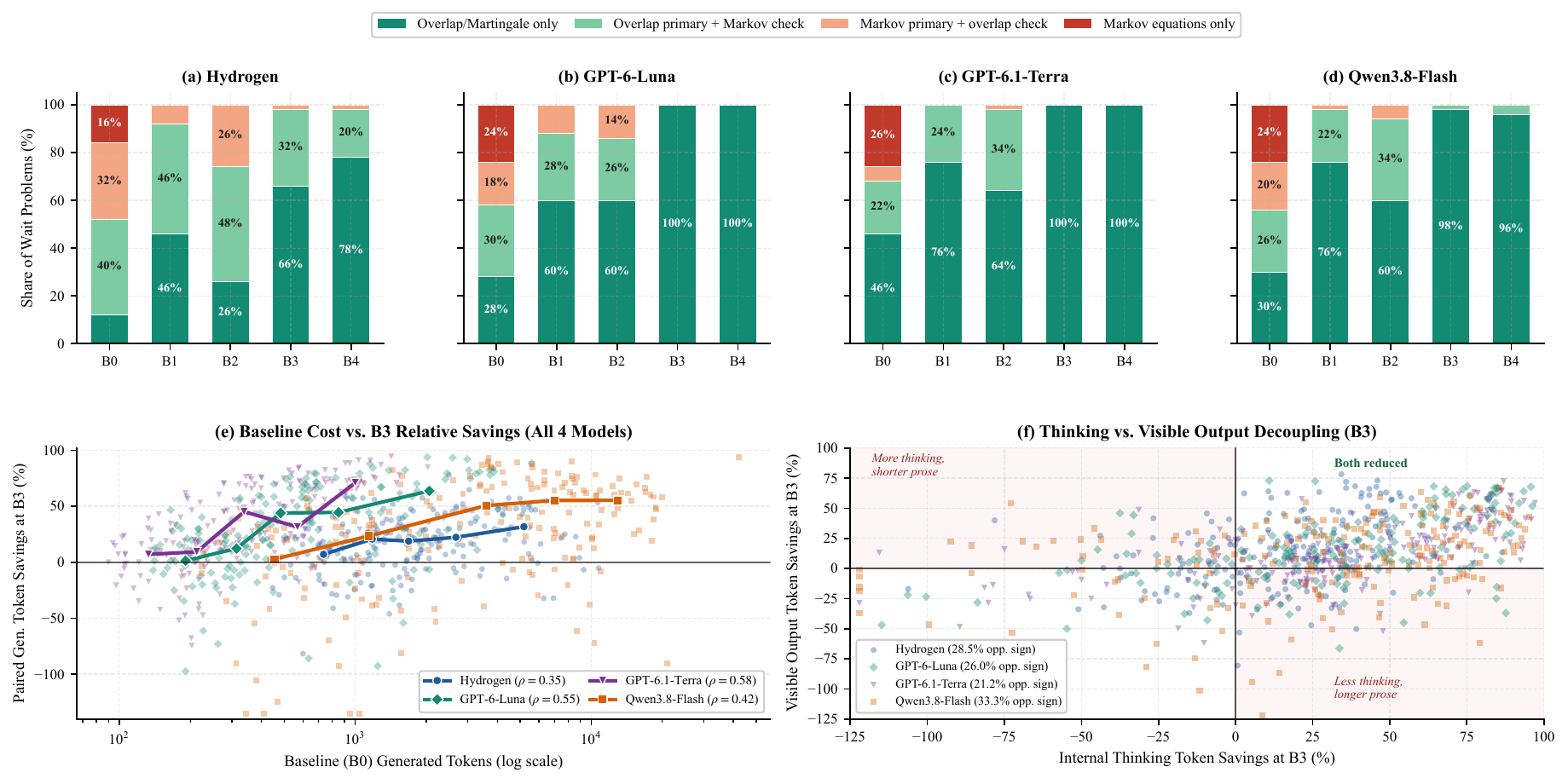}
  \caption{\textbf{Level~3 structural insight (``noticing''), complexity scaling, and thinking/writing decoupling across all four models.} \textbf{(a--d)}~Primary derivation strategy across all 50 \TopicWait{} items from \Bzero{} to \Bfour{}. Sparse lessons eliminate Markov-primary derivations on every model (reaching 100\% overlap-only at \Bthree{}/\Bfour{} on both \Luna{} and \Terra{}, and 98\% on \Qwen{}). \textbf{(e)}~Paired relative generation savings at \Bthree{} vs.\ baseline \Bzero{} generated tokens (5-quantile binned medians), showing monotonic complexity scaling. \textbf{(f)}~Internal thinking vs.\ visible output token savings at \Bthree{}, revealing opposite-sign decoupling on 21.2--33.3\% of items (shaded quadrants).}
  \label{fig:fig3}
\end{figure}

Level~2 shows \emph{that} sparse lessons cut reasoning compute by 23--49\% without brevity prompts; Level~3 explains \emph{why}. In gifted mathematics coaching, the deepest gain comes from \emph{structural noticing}: spotting a pole--polar configuration in projective geometry, recognizing a 2D simplex Dirichlet symmetry in a double integral, or seeing that a pattern-waiting recurrence collapses to a two-term overlap credit sum \citep{chi1981categorization}. To test whether sparse guidance drives genuine strategy re-prioritization, we classify the visible derivation of every \TopicWait{} response across all 50 items, 5 tiers, and 4 models (\textbf{1,000 derivations}) by whether it leads with Markov linear equations or direct overlap/martingale sums, and whether it appends a redundant second verification (\Cref{fig:fig3}(a--d)).

At \Bzero{}, one-third to nearly half of all \TopicWait{} derivations lead with brute-force Markov state equations: \textbf{24/50} on \Hydrogen{}, \textbf{21/50} on \Luna{} (12 Markov-only, 9 Markov-first), \textbf{16/50} on \Terra{} (13 Markov-only, 3 Markov-first), and \textbf{22/50} on \Qwen{}. Even though these capable models already possess the martingale theorem in their weights, they frequently fail to \emph{notice} it as their first-choice lens. At \Bthree{}, Markov-primary derivations vanish across the board: all \textbf{83/83} baseline Markov-primary solutions---\textbf{24/24} (\Hydrogen{}), \textbf{21/21} (\Luna{}), \textbf{16/16} (\Terra{}), and \textbf{22/22} (\Qwen{})---switch to overlap-primary (with just 1 reverse transition out of 200 paired items; $\Delta\Pi_m \in [+0.32, +0.48]$). Pure overlap-only derivations surge from 12\% $\to$ 66\% (78\% at \Bfour{}) on \Hydrogen{}, from 28\% $\to$ \textbf{100\%} on \Luna{}, from 46\% $\to$ \textbf{100\%} on \Terra{} (50/50 at both \Bthree{} and \Bfour{}, cutting \TopicWait{} generation by 72.1--73.3\% with \textbf{50/50} wins), and from 30\% $\to$ \textbf{98\%} on \Qwen{}.

\begin{table}[tbp]
\centering
\caption{\textbf{Four paired case studies illustrating Level~3 structural insight (``noticing''), verification removal, misdirected noticing under under-scoped cues, and over-branching.} Every shown pair is 100\% correct with complete mathematical justification.}
\label{tab:cases}
\footnotesize
\setlength{\tabcolsep}{3.8pt}
\renewcommand{\arraystretch}{1.12}
\begin{tabularx}{\textwidth}{@{} >{\raggedright\arraybackslash}p{2.20cm} >{\raggedright\arraybackslash}p{2.85cm} >{\raggedright\arraybackslash}X >{\raggedright\arraybackslash}X @{}}
\toprule
\textbf{Mechanism} & \textbf{Model / Item} & \textbf{Without Lesson (\Bzero{})} & \textbf{With Sparse Lesson} \\
\midrule
\textbf{1. Constructive noticing (Markov $\to$ overlap)} &
  \Hydrogen{}, \Luna{} \& \Terra{} \newline \texttt{wait-5-5} (ans: 384) &
  \Hydrogen{} and \Luna{} construct 7-state absorbing Markov chains ($E_0,\dots,E_6$) and eliminate algebraically (\Terra{} pairs overlap with a recurrence for $E_0-E_3$). \newline
  \emph{Hyd: Think 4,028; 40.4s. Luna: 3,360; 28.3s. Terra: 855; 15.6s.} &
  \textbf{\Bthree{}:} All three apply direct overlap-sum subtraction ($(2+4+8+384)-(2+4+8)=384$) in two lines with no Markov elimination. \newline
  \emph{Hyd: 2,061 ($-49\%$); 13.0s. Luna: 516 ($-85\%$); 7.3s. Terra: 211 ($-75\%$); 5.5s.} \\
\addlinespace[3pt]
\textbf{2. Verification removal} &
  \Hydrogen{} \newline \texttt{wait-4-8} (ans: 2130) &
  Solves cleanly via gambler martingale ($2214-84=2130$), then writes a full second Markov linear-system proof to double-check. \newline
  \emph{Think: 5,450; Chars: 1,492; Tot: 6,597; 35.1s.} &
  \textbf{\Bthree{}:} Lists target borders ($3^3+3^7=2214$) and history credits ($3^1+3^4=84$) directly with no redundant second proof. \newline
  \emph{Think: 2,531 ($-54\%$); Chars: 701 ($-53\%$); Tot: 3,470; 18.7s.} \\
\addlinespace[3pt]
\textbf{3. Misdirected noticing (1D cue on 2D integral)} &
  \Qwen{} \& \Terra{} \newline \texttt{beta-5-3} (ans: 800) &
  Both models immediately invoke the 2D Dirichlet simplex identity ($200\cdot 1!2!2!/7!$) to obtain $800$. \newline
  \emph{Qwen: Think 754; Tot 1,094; 9.9s.} \newline
  \emph{Terra: Think 110; Tot 332; 4.0s.} &
  \textbf{1D lesson (\Bone{}--\Bthree{}):} Both abandon the 2D shortcut to force the lesson's 1D $200 J(2,2)J(1,5)$ iterated integral (\emph{Qwen \Bthree{}: Think 2,932 [$+289\%$]; Terra \Bone{}/\Btwo{}: 198/290 [$+80\%/+164\%$]; 0/10 wins on \texttt{beta-5}}). \newline
  \textbf{\Bfour{} (+2D):} Both restore the 2D Dirichlet formula directly (\emph{Qwen: 548 [$-27\%$]; Terra: 72 [$-35\%$], 3.2s, 10/10 wins on \texttt{beta-5}}). \\
\addlinespace[3pt]
\textbf{4. Over-branching counterexample} &
  \Qwen{} \newline \texttt{rook-5-8} (ans: 14064) &
  Computes rook coefficients $r_1,\dots,r_5$ row-by-row and applies $t=1$ inclusion--exclusion. \newline
  \emph{Think: 20,517; Chars: 613; Tot: 21,151; 167.4s.} &
  \textbf{\Bthree{}:} Adopts deletion--contraction branching from the lesson, nearly doubling internal thinking despite shorter prose. \newline
  \emph{Think: 39,475 ($+92\%$); Chars: 454 ($-26\%$); Tot: 40,342; 392.6s.} \\
\bottomrule
\end{tabularx}
\end{table}

\Cref{tab:cases} crystallizes how structural noticing succeeds---and how it can misfire. Case~1 (\texttt{wait-5-5}, answer 384) captures the exact analog of noticing a pole--polar shortcut: at \Bzero{}, \Hydrogen{} and \Luna{} build 7-state Markov linear systems (while \Terra{} writes a recurrence); at \Bthree{}, all three write $(2+4+8+384)-(2+4+8)=384$ in two lines, slashing thinking tokens by 49\%, 85\%, and 75\% and latency by 65--74\%. Case~2 (\texttt{wait-4-8}) highlights a second gain: sparse framing gives \Hydrogen{} confidence to stop after the direct martingale without writing a redundant Markov verification proof. Crucially, Case~3 (\texttt{beta-5-3}) exposes the flip side of noticing on double integrals: at \Bzero{}, both \Qwen{} and \Terra{} already recognize the 2D simplex Dirichlet identity ($200\cdot 1!2!2!/7!$); yet given a 1D-only Beta lesson (\Bone{}--\Bthree{}), \emph{both models independently abandon the 2D shortcut} and force the integral into nested 1D $200 J(2,2)J(1,5)$ form---driving \Terra{} to 0/10 wins on \texttt{beta-5} at \Bone{}---before immediately restoring the 2D formula once \Bfour{} adds it (cutting thinking 27\% and 35\% below \Bzero{} and flipping \Terra{} to 10/10 wins). Case~4 (\texttt{rook-5-8}) illustrates when a suggested recursive strategy triggers backtracking blowup instead of compression.

\subsection{The Double-Edged Sword: Too Little Interferes, Too Much Taxes}
\label{sec:heterogeneity}

\begin{figure}[tbp]
  \centering
  \includegraphics[width=\textwidth]{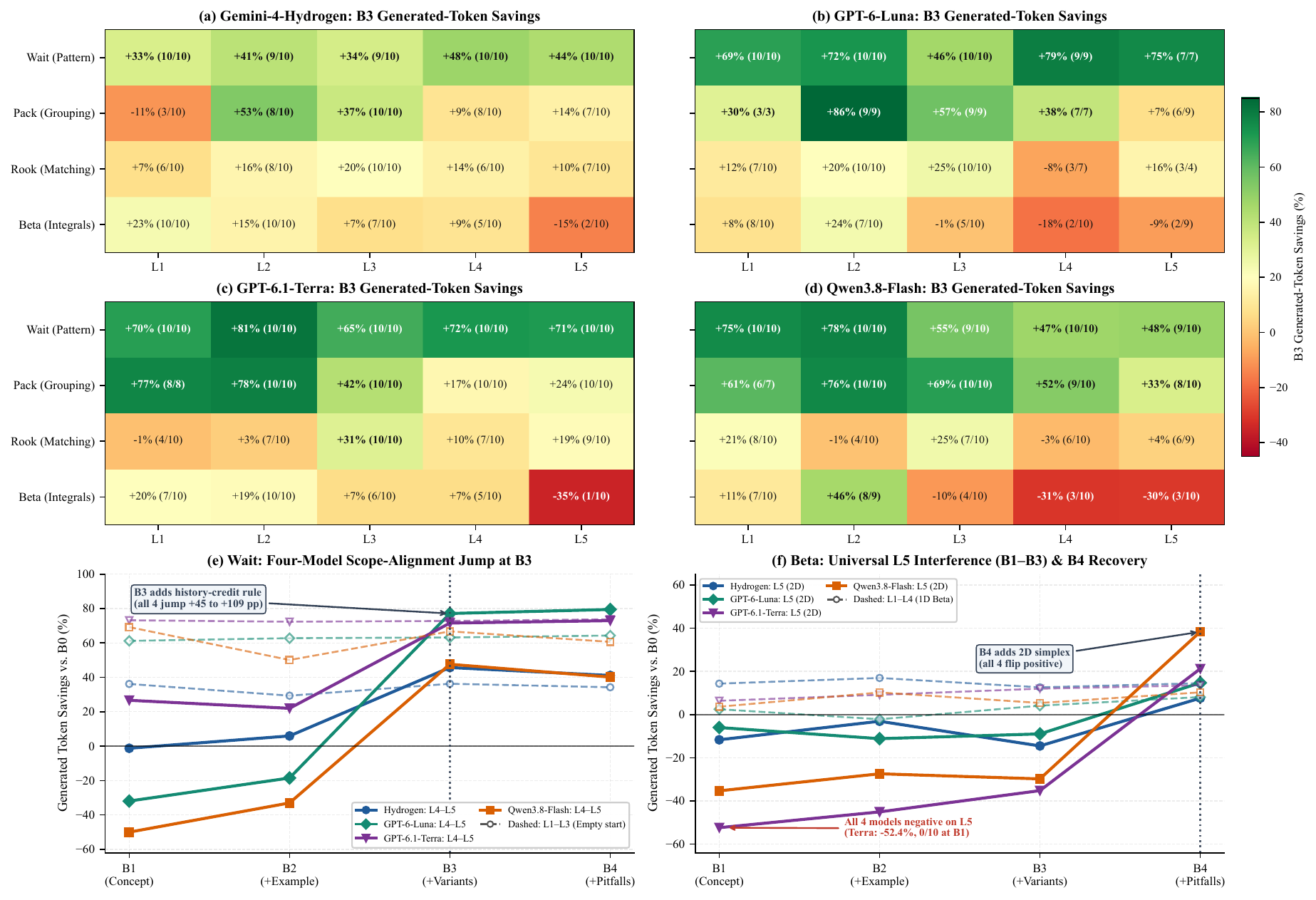}
  \caption{\textbf{The double-edged sword of sparse guidance: synchronized four-model scope-alignment transitions and interference.} \textbf{(a--d)}~20-cell heatmaps of \Bthree{} generated-token savings across all four models, showing consistent cross-family structure (\TopicWait{}/\TopicPack{} high-gain green vs.\ \TopicBeta{} \texttt{L5} interference red). \textbf{(e)}~\TopicWait{}: \texttt{L1}--\texttt{L3} (dashed) gain immediately at \Bone{}, whereas \texttt{L4}--\texttt{L5} (solid, non-empty history) stall or regress at \Bone{}/\Btwo{} before all four models jump synchronously at \Bthree{} ($+45.7\%$, $+77.1\%$, $+71.6\%$, $+47.6\%$). \textbf{(f)}~\TopicBeta{}: \texttt{L5} (solid, 2D simplex) is \emph{strictly negative} under 1D-only \Bone{}--\Bthree{} on \emph{all four models}---most severely on \Terra{} ($-52.4\%$, 0/10 shorter at \Bone{})---before flipping positive simultaneously on all four models at \Bfour{} ($+7.6\%$, $+14.7\%$, $+21.2\%$ [10/10], $+38.3\%$).}
  \label{fig:fig2}
\end{figure}

Case~3 is not an isolated anomaly; across all 20 topic--level cells (\Cref{tab:by_topic} and \Cref{fig:fig2}), sparse teaching operates inside a sharp two-sided boundary. Giving \emph{too little} (under-scoped) instruction induces synchronized interference across all four models, whereas giving \emph{too much} (over-scoped) instruction imposes expertise-reversal redundancy and prompt-token tax.

\begin{table}[tbp]
\centering
\caption{\textbf{Per-topic efficiency breakdown on matched both-correct pairs (\Bone{}--\Bfour{} vs.\ \Bzero{}) across all four models.} Reports baseline \Bzero{} mean generated tokens, aggregate generated-token savings (Gen.), net total-token savings including lesson prompt (Tot.), and win rate (items shorter).}
\label{tab:by_topic}
\scriptsize
\setlength{\tabcolsep}{2.2pt}
\renewcommand{\arraystretch}{1.09}
\begin{tabular}{@{}l l r rrr rrr rrr rrr@{}}
\toprule
\textbf{Model} & \textbf{Topic} & \textbf{B0} & \multicolumn{3}{c}{\textbf{\Bone{} (Concept)}} & \multicolumn{3}{c}{\textbf{\Btwo{} (+Example)}} & \multicolumn{3}{c}{\textbf{\Bthree{} (+Variants)}} & \multicolumn{3}{c}{\textbf{\Bfour{} (+Pitfalls)}} \\
\cmidrule(lr){4-6}\cmidrule(lr){7-9}\cmidrule(lr){10-12}\cmidrule(lr){13-15}
& & & Gen. & Tot. & Win & Gen. & Tot. & Win & Gen. & Tot. & Win & Gen. & Tot. & Win \\
\midrule
\multirow{4}{*}{\Hydrogen{}}
  & \TopicWait{} & 3,106 & $+13.7\%$ & $+9.5\%$  & 38/50 & $+15.3\%$ & $+8.4\%$  & 44/50 & $\mathbf{+41.9\%}$ & $\mathbf{+28.4\%}$ & 48/50 & $+38.4\%$ & $+20.9\%$ & 47/50 \\
  & \TopicPack{} & 1,769 & $\mathbf{+25.6\%}$ & $\mathbf{+19.3\%}$ & 45/50 & $+24.5\%$ & $+15.4\%$ & 40/50 & $+20.9\%$ & $+4.0\%$  & 36/50 & $+25.3\%$ & $+4.1\%$  & 41/50 \\
  & \TopicRook{} & 3,467 & $+6.3\%$  & $+2.7\%$  & 33/50 & $+9.6\%$  & $+3.6\%$  & 37/50 & $\mathbf{+12.8\%}$ & $+3.1\%$  & 37/50 & $+9.2\%$  & $-3.8\%$  & 34/50 \\
  & \TopicBeta{} & 1,286 & $+7.6\%$  & $+0.4\%$  & 30/50 & $+11.8\%$ & $-0.4\%$  & 37/50 & $+5.6\%$  & $-15.1\%$ & 34/50 & $\mathbf{+12.7\%}$ & $-18.5\%$ & 38/50 \\
\midrule
\multirow{4}{*}{\Luna{}}
  & \TopicWait{} & 1,367$^*$ & $-0.1\%$  & $-10.4\%$ & 36/42 & $+5.1\%$  & $-11.5\%$ & 36/46 & $+73.1\%$ & $\mathbf{+37.5\%}$ & \textbf{46/46} & $\mathbf{+74.6\%}$ & $+27.8\%$ & \textbf{44/44} \\
  & \TopicPack{} & 1,166$^*$ & $\mathbf{+53.5\%}$ & $\mathbf{+39.4\%}$ & 36/38 & $+50.6\%$ & $+32.3\%$ & 36/39 & $+45.6\%$ & $+15.1\%$ & 34/37 & $+53.2\%$ & $+14.3\%$ & 35/37 \\
  & \TopicRook{} &   739$^*$ & $+5.8\%$  & $-9.5\%$  & 30/41 & $+9.3\%$  & $-14.7\%$ & 33/43 & $+8.8\%$  & $-32.0\%$ & 33/41 & $\mathbf{+12.2\%}$ & $-44.8\%$ & 30/39 \\
  & \TopicBeta{} &   292$^*$ & $+0.7\%$  & $-25.9\%$ & 25/49 & $-4.1\%$  & $-47.0\%$ & 27/48 & $+1.5\%$  & $-73.4\%$ & 24/49 & $\mathbf{+9.5\%}$  & $-106.7\%$& 31/47 \\
\midrule
\multirow{4}{*}{\Terra{}}
  & \TopicWait{} &   691     & $+45.1\%$ & $+20.9\%$ & 48/50 & $+41.9\%$ & $+5.8\%$  & 42/50 & $+72.1\%$ & $+7.4\%$  & \textbf{50/50} & $\mathbf{+73.3\%}$ & $-8.5\%$  & \textbf{50/50} \\
  & \TopicPack{} &   487$^*$ & $+48.4\%$ & $\mathbf{+21.6\%}$ & 46/48 & $+47.2\%$ & $+11.4\%$ & 45/48 & $+51.6\%$ & $-11.8\%$ & \textbf{48/48} & $\mathbf{+56.0\%}$ & $-21.6\%$ & \textbf{48/48} \\
  & \TopicRook{} &   512$^*$ & $+15.5\%$ & $-8.8\%$  & 36/48 & $+13.7\%$ & $-21.8\%$ & 33/50 & $\mathbf{+16.2\%}$ & $-39.9\%$ & 37/50 & $+9.5\%$  & $-65.6\%$ & 33/50 \\
  & \TopicBeta{} &   198     & $-6.7\%$  & $-40.0\%$ & 26/50 & $-2.9\%$  & $-60.5\%$ & 30/50 & $+1.5\%$  & $-98.3\%$ & 29/50 & $\mathbf{+15.2\%}$ & $-141.0\%$& 45/50 \\
\midrule
\multirow{4}{*}{\Qwen{}}
  & \TopicWait{} & 6,760     & $-13.9\%$ & $-15.2\%$ & 33/50 & $-7.8\%$  & $-10.6\%$ & 30/50 & $\mathbf{+53.4\%}$ & $\mathbf{+46.7\%}$ & 48/50 & $+46.4\%$ & $+38.1\%$ & 45/50 \\
  & \TopicPack{} & 8,556     & $\mathbf{+62.2\%}$ & $\mathbf{+59.9\%}$ & 43/47 & $+50.8\%$ & $+48.1\%$ & 42/47 & $+59.0\%$ & $+54.4\%$ & 43/47 & $+58.8\%$ & $+53.4\%$ & 42/47 \\
  & \TopicRook{} & 5,038$^*$ & $\mathbf{+12.9\%}$ & $\mathbf{+10.0\%}$ & 31/49 & $+6.5\%$  & $+2.3\%$  & 30/49 & $+4.1\%$  & $-2.2\%$  & 31/49 & $+7.1\%$  & $-1.7\%$  & 34/50 \\
  & \TopicBeta{} & 1,019$^*$ & $-8.7\%$  & $-15.1\%$ & 17/49 & $-2.0\%$  & $-15.0\%$ & 22/48 & $-5.8\%$  & $-28.2\%$ & 25/49 & $\mathbf{+19.1\%}$ & $-17.9\%$ & 28/49 \\
\bottomrule
\multicolumn{15}{@{}p{\textwidth}@{}}{\scriptsize $^*$Baseline \Bzero{} mean shown for the \Bthree{} matched both-correct subset; full 20-cell matrices for all four models appear in \Cref{app:cells}.}
\end{tabular}
\end{table}

\paragraph{Hazard~1 --- Too Little Interferes (Scope-Mismatch Interference).}
\Cref{fig:fig2}(e,f) documents two synchronized four-model phase transitions at our curriculum's built-in scope boundaries. In \TopicWait{}, empty-start levels \texttt{L1}--\texttt{L3} fall directly inside \Bone{}'s scope and immediately gain $+36.2\%$ (\Hydrogen{}), $+61.2\%$ (\Luna{}), $+73.2\%$ (\Terra{}, 30/30), and $+69.2\%$ (\Qwen{}). By contrast, non-empty-history levels \texttt{L4}--\texttt{L5} regress under \Bone{} on three models ($-1.2\%$, $-31.9\%$, $-50.0\%$) and stall on \Terra{} ($+22.0\%$ at \Btwo{}, only 4/10 \texttt{wait-5} wins). The instant \Bthree{} adds history-credit subtraction, all four models leap by $+45$ to $+109$\,pp to \textbf{+45.7\%} (\Hydrogen{}, 20/20), \textbf{+77.1\%} (\Luna{}, 16/16), \textbf{+71.6\%} (\Terra{}, 20/20), and \textbf{+47.6\%} (\Qwen{}, 19/20). Symmetrically, on 2D simplex \TopicBeta{} \texttt{L5}, \emph{all four models} suffer strictly negative savings across every 1D-only tier \Bone{}--\Bthree{}---\Hydrogen{} ($-11.7\%$ to $-14.5\%$), \Luna{} ($-6.0\%$ to $-11.2\%$), \Qwen{} ($-27.4\%$ to $-35.3\%$), and \Terra{}, which drops to \textbf{$-52.4\%$ (0/10)} at \Bone{}, $-45.1\%$ at \Btwo{}, and $-35.2\%$ at \Bthree{}---before \Bfour{} supplies the 2D identity and flips all four positive simultaneously (\textbf{+7.6\%}, \textbf{+14.7\%}, \textbf{+21.2\% [10/10]}, and \textbf{+38.3\%}).

\paragraph{Hazard~2 --- Too Much Taxes (Expertise Reversal and Complexity Scaling).}
Conversely, mirroring the \emph{expertise reversal effect} \citep{kalyuga2003expertise}, verbose lessons degrade single-turn net efficiency whenever a model already solves a domain rapidly. On compact \TopicBeta{} (198--1,286 baseline tokens), uniform \Bthree{}/\Bfour{} prompts push unweighted net total tokens sharply negative ($-15.1\%$ to $-141.0\%$). On \TopicPack{}, where \Bone{} already supplies the core grouping insight, \Bone{} alone captures nearly the entire benefit ($+19.3\%$ to $+59.9\%$ net total across all four models; $\Lambda_1 = 71.9\times$ on \Qwen{}). Across all 200 items, baseline reasoning effort strongly predicts efficiency gains (\Cref{fig:fig3}(e)): Spearman rank correlations between baseline \Bzero{} generated tokens and \Bthree{} absolute savings are $\rho = 0.553$ (\Hydrogen{}), $0.702$ (\Luna{}), \textbf{$0.754$} (\Terra{}, $p=1.36\times 10^{-37}$), and $0.678$ (\Qwen{}), with relative percentage-saving correlations $\rho = 0.346$, $0.551$, \textbf{$0.577$}, and $0.424$ (all $p < 10^{-6}$). Together, Hazards~1 and~2 show why uniform, one-size-fits-all teaching is structurally suboptimal.

\subsection{Closing the Loop (Differentiated Instruction): Out-of-Sample Adaptive Teaching}
\label{sec:adaptive}

Because too little guidance interferes on complex variants while too much taxes fast domains and compact students, gifted education closes the loop through \textbf{differentiated instruction}: selecting lesson granularity dynamically for each student and problem family. We evaluate this principle strictly out-of-sample via 2-fold cross-validation across our disjoint item forms (Form~A $\leftrightarrow$ Form~B). On the training form, for each topic (4 strata) or topic--level cell (20 strata), we choose the tier $b^* \in \{0,\dots,4\}$ minimizing total tokens (breaking ties by training accuracy), freeze $b^*$, and evaluate on the held-out form, pooling all 200 out-of-sample items.

\begin{table}[tbp]
\centering
\caption{\textbf{Strict 2-fold (Form~A $\leftrightarrow$ Form~B) out-of-sample differentiated teaching vs.\ uniform curricula across all four models ($N=200$ items).} Adaptive policies select $b^* \in \{0,\dots,4\}$ on one form and evaluate on the disjoint form. The final two columns compare adaptive unweighted net total tokens against each model's strongest uniform tier (\Bthree{} for \Hydrogen{}, \Luna{}, \Qwen{}; \Bone{} for \Terra{}).}
\label{tab:adaptive}
\footnotesize
\setlength{\tabcolsep}{3.0pt}
\renewcommand{\arraystretch}{1.07}
\begin{tabular}{@{}l l c r r r c@{}}
\toprule
\textbf{Model} & \textbf{Policy} & \textbf{OOS Acc.} & \textbf{Lesson Tok.} & \textbf{Net Save vs.\ \Bzero{}} & \textbf{vs.\ Best Unif.} & \textbf{$p$ vs.\ Best} \\
\midrule
\multirow{6}{*}{\Hydrogen{}}
  & Uniform \Bone{}            & 200/200 & 101.5 & $+7.74\%$  & $-1.17\%$ & --- \\
  & Uniform \Btwo{}            & 200/200 & 174.0 & $+6.82\%$  & $-2.19\%$ & --- \\
  & Uniform \Bthree{} (best)   & 200/200 & 321.2 & $+8.81\%$  & $0.00\%$  & --- \\
  & Uniform \Bfour{}           & 200/200 & 438.8 & $+3.57\%$  & $-5.74\%$ & --- \\
  & \textbf{OOS Topic-Adaptive}& \textbf{200/200} & \textbf{174.0} ($-46\%$) & $\mathbf{+12.93\%}$ & $\mathbf{+4.52\%}$ & $1.88\times 10^{-8}$ \\
  & \textbf{OOS Cell-Adaptive} & \textbf{200/200} & \textbf{130.5} ($-59\%$) & $\mathbf{+14.92\%}$ & $\mathbf{+6.70\%}$ & $8.59\times 10^{-14}$ \\
\midrule
\multirow{6}{*}{\Luna{}}
  & Uniform \Bone{}            & 187/200 & 115.8 & $+2.74\%$  & $-6.74\%$ & --- \\
  & Uniform \Btwo{}            & 189/200 & 193.8 & $+0.51\%$  & $-9.19\%$ & --- \\
  & Uniform \Bthree{} (best)   & 190/200 & 348.2 & $+8.88\%$  & $0.00\%$  & --- \\
  & Uniform \Bfour{}           & 185/200 & 475.5 & $+1.36\%$  & $-8.26\%$ & --- \\
  & \textbf{OOS Topic-Adaptive}& 186/200 & \textbf{212.9} ($-39\%$) & $\mathbf{+17.63\%}$ & $\mathbf{+9.60\%}$ & $5.81\times 10^{-9}$ \\
  & \textbf{OOS Cell-Adaptive} & 186/200 & \textbf{111.3} ($-68\%$) & $\mathbf{+21.30\%}$ & $\mathbf{+13.63\%}$ & $1.07\times 10^{-16}$ \\
\midrule
\multirow{6}{*}{\Terra{}}
  & Uniform \Bone{} (best)     & 198/200 & 115.8 & $+6.93\%$  & $0.00\%$   & --- \\
  & Uniform \Btwo{}            & 200/200 & 193.8 & $-6.73\%$  & $-14.68\%$ & --- \\
  & Uniform \Bthree{}          & 200/200 & 348.2 & $-21.86\%$ & $-30.94\%$ & --- \\
  & Uniform \Bfour{}           & 200/200 & 475.5 & $-41.52\%$ & $-52.06\%$ & --- \\
  & \textbf{OOS Topic-Adaptive}& \textbf{200/200} & \textbf{58.0} ($-50\%$) & $\mathbf{+13.66\%}$ & $\mathbf{+7.23\%}$ & $4.46\times 10^{-11}$ \\
  & \textbf{OOS Cell-Adaptive} & 199/200 & \textbf{84.1} ($-27\%$) & $\mathbf{+16.85\%}$ & $\mathbf{+10.65\%}$ & $2.57\times 10^{-14}$ \\
\midrule
\multirow{6}{*}{\Qwen{}}
  & Uniform \Bone{}            & 199/200 &  98.0 & $+21.02\%$ & $-19.14\%$ & --- \\
  & Uniform \Btwo{}            & 198/200 & 171.5 & $+13.23\%$ & $-30.90\%$ & --- \\
  & Uniform \Bthree{} (best)   & 199/200 & 312.0 & $+33.71\%$ & $0.00\%$   & --- \\
  & Uniform \Bfour{}           & 200/200 & 424.8 & $+31.59\%$ & $-3.20\%$  & --- \\
  & \textbf{OOS Topic-Adaptive}& 198/200 & \textbf{177.0} ($-43\%$) & $\mathbf{+38.20\%}$ & $\mathbf{+6.77\%}$ & $2.88\times 10^{-2}$ \\
  & \textbf{OOS Cell-Adaptive} & \textbf{199/200} & \textbf{169.3} ($-46\%$) & $\mathbf{+39.16\%}$ & $\mathbf{+8.23\%}$ & $1.39\times 10^{-5}$ \\
\bottomrule
\end{tabular}
\end{table}

\begin{figure}[tbp]
  \centering
  \includegraphics[width=\textwidth]{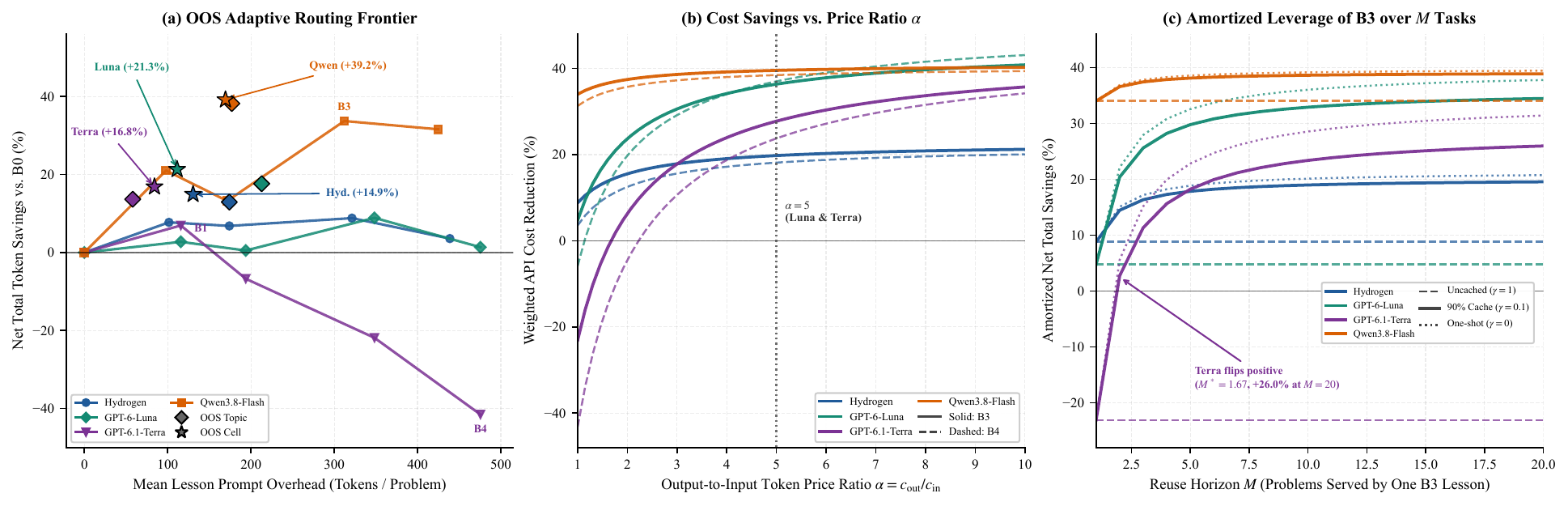}
  \caption{\textbf{Closing the loop via differentiated instruction: Pareto dominance, pricing sensitivity, and multi-task amortization.} \textbf{(a)}~Strict 2-fold out-of-sample (Form~A $\leftrightarrow$ Form~B) adaptive routing strictly Pareto-dominates every uniform tier \Bzero{}--\Bfour{} on all four models, raising unweighted net total savings to $+14.9\%$ (\Hydrogen{}), $+21.3\%$ (\Luna{}), $+16.8\%$ (\Terra{}), and $+39.2\%$ (\Qwen{}) with 27--68\% lower teaching overhead than each model's best uniform tier. \textbf{(b)}~Weighted API cost savings across output-to-input price ratios $\alpha \in [1,10]$ ($\alpha=5$ marks \Luna{} and \Terra{}'s published pricing). \textbf{(c)}~Amortized net total savings of one \Bthree{} lesson reused over $M$ tasks under uncached ($\gamma=1$), 90\% cached ($\gamma=0.1$), and one-shot ($\gamma=0$) delivery.}
  \label{fig:fig4}
\end{figure}

As \Cref{tab:adaptive} and \Cref{fig:fig4}(a) show, differentiated out-of-sample routing \textbf{strictly Pareto-dominates every uniform curriculum on every model}. The leverage is most dramatic on compact-baseline students: on \Luna{}, cell-adaptive selection more than doubles uniform \Bthree{}'s net savings ($8.88\% \to \mathbf{21.30\%}$, $p=1.07\times 10^{-16}$) while cutting lesson prompt overhead by \textbf{68\%}; on \Terra{}, topic-adaptive routing selects \emph{identically across both folds} (\TopicWait{}: \Bone{}, \TopicPack{}: \Bone{}, \TopicRook{}: \Bzero{}, \TopicBeta{}: \Bzero{}), reaching \textbf{200/200 (100.0\%)} accuracy with just \textbf{58.0 lesson tokens} ($-50\%$ vs.\ \Bone{}, $-83\%$ vs.\ \Bthree{}) and doubling net total savings to \textbf{+13.66\%}, while cell-adaptive reaches \textbf{+16.85\%} ($p=2.57\times 10^{-14}$). Optimizing directly for \Terra{}'s actual $\alpha=5$ API dollar cost lifts uniform \Bthree{}'s $+28.64\%$ cost reduction to \textbf{+32.61\%} (topic-adaptive, 200/200) and \textbf{+35.39\%} (cell-adaptive, 200/200, $p=7.48\times 10^{-15}$). Both \Hydrogen{} ($8.81\% \to 14.92\%$) and \Qwen{} ($33.71\% \to 39.16\%$) exhibit the exact same Pareto dominance.

\paragraph{Economic Pricing and Multi-Task Amortization.}
\Cref{fig:fig4}(b,c) connects token efficiency to real deployment costs via \Cref{prop:amort}. At $\alpha = 5$ (actual pricing for both \Luna{} and \Terra{}), uniform \Bthree{} cuts weighted API cost by \textbf{19.79\%} (\Hydrogen{}), \textbf{36.38\%} (\Luna{}; \textbf{37.02\%} at \Bfour{}), \textbf{27.77\%} (\Terra{}; \textbf{26.21\%} at \Bone{}), and \textbf{39.57\%} (\Qwen{}). Under multi-task reuse, one-shot break-even horizons for \Bthree{} are $M^* = 0.59$ (\Hydrogen{}), $0.88$ (\Luna{}), \textbf{1.67} (\Terra{}), and $0.14$ (\Qwen{}) tasks. Under 90\% prompt caching ($\gamma=0.1$), amortized unweighted net total savings by $M=20$ tasks climb to \textbf{19.5\%} (\Hydrogen{}), \textbf{34.5\%} (\Luna{}), \textbf{+26.0\%} (\Terra{}, flipping sharply from $-23.1\%$ single-turn), and \textbf{38.9\%} (\Qwen{}).

\section{Discussion}
\label{sec:discussion}

\begin{takeawaybox}[Gifted Education for Capable Reasoning LLMs]
When a reasoning model already answers every question right, sparse teaching still unlocks three connected gains: slashing reasoning compute and latency (\textbf{Efficiency}), helping the model notice hidden mathematical structure and invoke canonical shortcuts (\textbf{Structural Insight}), and tailoring lesson granularity to student and task so cues neither under-scope into interference nor over-scope into redundancy (\textbf{Differentiated Instruction}).
\end{takeawaybox}

\paragraph{From Error-Only Tutoring to Gifted Coaching.}
Standard multi-agent teacher policies trigger guidance only when a student answers incorrectly. Our four-model findings demonstrate why error-only intervention misses the highest-leverage regime of frontier LLMs. Just as a strong mathematics student who already knows projective geometry or Dirichlet integrals can still lose twenty minutes to brute-force algebra without a cue to \emph{notice} the right structure, a reasoning model at 99--100\% accuracy routinely spends hundreds to thousands of thinking tokens traversing indirect derivations or writing redundant verification proofs. Precisely because teacher and student share extensive prior knowledge, sparse structural framing yields outsized communication leverage ($\Lambda_1$ up to $11.95\times$ overall and $71.9\times$ on \TopicPack{} \Bone{}). Teacher allocation policies should therefore trigger on \emph{excessive reasoning effort relative to problem structure} (\Cref{fig:fig3}(e)), not errors alone.

\paragraph{Differentiated External Memory and Executable Cheat Sheets.}
Keeping lessons in single-turn context resembles an open-book test, leading many to assume that persistent teaching requires weight updates (LoRA or SFT). Human gifted education suggests a cleaner non-parametric alternative: \emph{the teacher leaves the room, while the student keeps a concise, self-curated cheat sheet} \eqref{eq:external_memory}. Freezing weights $\theta$ and maintaining a bounded external notebook paired with a compact \emph{structural index} preserves base capabilities, makes transferred knowledge transparent, and amortizes one-time coaching over arbitrarily many future tasks (\Cref{prop:amort}).

Our results highlight a key design principle for such notebooks: \emph{mathematical completeness differs from student-specific executability}. A cheat sheet that omits a single bridging rule (such as searching all prefixes of the target word for history credits) can trigger severe interference, whereas a verbose checklist (\Bfour{}) imposes a prompt tax exceeding the entire baseline compute of an ultra-compact student like \Terra{}. Because our present protocol supplies topic-matched cues in a single turn, the natural next frontier is a closed-teacher, mixed-topic exam where frozen-weight students must \emph{autonomously recognize} which entry of their self-edited cheat sheet applies---avoiding the scope-mismatch interference we observed on \TopicWait{} \texttt{L4}--\texttt{L5} and \TopicBeta{} \texttt{L5}---potentially paired with student-initiated active questioning.

\paragraph{Limitations.}
Our empirical conclusions reflect four commercial reasoning models evaluated in fixed provider configurations on 200 procedurally generated Chinese mathematics problems with exact integer answers. Because lessons were delivered topic-matched in independent single-turn prompts with one sample per cell, extending these findings to English corpora, open-ended proofs, coding, autonomous mixed-topic retrieval, and closed-book retention remains important future work.

\section{Related Work}
\label{sec:related}

\paragraph{Machine Teaching, ZPD, and Pedagogical ICL.}
Classical machine teaching seeks minimal training sets that steer a learner to a target hypothesis \citep{zhu2015machine,liu2017iterative}. Building on in-context learning \citep{brown2020language}, recent studies apply Vygotsky's ZPD \citep{vygotsky1978mind} to LLMs: \citet{cui2025zpd} select demonstrations that maximize accuracy gains, \citet{li2026teachbench} benchmark syllabus-grounded teaching on exam accuracy, and \citet{fu2026rules} show that models often learn better in context from explicit rules than from input--output pairs. We extend this literature above the accuracy ceiling where accuracy-defined ZPD vanishes, showing that sparse structural rules drive substantial efficiency and strategy gains---and exposing synchronized scope-mismatch interference when rules are narrower than the problem.

\paragraph{Test-Time Compute and Reasoning Efficiency.}
Chain-of-thought prompting \citep{wei2022chain} and reinforcement-learned reasoning models \citep{deepseek2025r1,snell2024scaling,muennighoff2025s1} trade test-time compute for accuracy, often exhibiting severe \emph{overthinking} on already-solved items \citep{chen2024overthinking,sui2025stop}. Existing remedies primarily constrain output length or style---via explicit token budgets \citep{han2024tokenbudget}, conciseness prompts \citep{nayab2024concise}, terse drafting formats \citep{xu2025chainofdraft}, or length-penalized post-training \citep{sui2025stop}. Our prompts impose \emph{no brevity constraint whatsoever}: the 23--49\% compute reductions emerge purely from structural guidance that redirects the student's mathematical strategy.

\paragraph{Cognitive Science of Expertise and Non-Parametric Memory.}
Our mechanisms echo foundational findings in cognitive science: \citet{chi1981categorization} showed that experts categorize problems by deep structural principles rather than surface features, paralleling our universal \TopicWait{} strategy shift, while Cognitive Load Theory \citep{sweller1988cognitive} and the \emph{Expertise Reversal Effect} \citep{kalyuga2003expertise} explain why redundant scaffolding slows down capable learners. In parallel, recent agent architectures accumulate reusable text knowledge without weight updates, including Reflexion \citep{shinn2023reflexion}, ExpeL \citep{zhao2024expel}, Buffer of Thoughts \citep{yang2024buffer}, and Dynamic Cheatsheet \citep{suzgun2025cheatsheet}. Our leverage analysis and four-model scope-alignment transitions show how such external memories must be curated: concise, scope-indexed structural cues maximize leverage, whereas under-scoped hints or verbose checklists actively degrade reasoning efficiency.

\section{Conclusion}
\label{sec:conclusion}

\emph{What can a teacher still improve when the student already gets every answer right?} Across 4,000 zero-truncation evaluations of four frontier reasoning models spanning an $11.2\times$ baseline verbosity spectrum, we show that gifted education unlocks substantial instructional value well beyond accuracy saturation. Even when \textbf{Remediation} is exhausted---including \Hydrogen{} at 200/200 across every tier---sparse lessons deliver large \textbf{Efficiency} gains (22.7--49.4\% lower generation, 22.5--43.1\% lower latency, 19.8--39.6\% lower 5:1 API cost) powered by \textbf{Structural Insight}: helping capable models \emph{notice} hidden structure and invoke canonical shortcuts (converting 83/83 Markov-primary \TopicWait{} derivations, reaching 100\% overlap-only on \Luna{} and \Terra{}). Because too little guidance misdirects noticing (driving all four models negative on 2D \TopicBeta{} \texttt{L5} under 1D lessons) while too much imposes redundancy, \textbf{Differentiated Instruction} closes the loop: out-of-sample adaptive teaching tailored to student and task strictly Pareto-dominates every uniform curriculum on all four models while cutting teaching overhead by 27--68\%. Reframing LLM pedagogy from error correction to gifted coaching opens a principled path toward frozen-weight, student-curated external cheat sheets and autonomous structural noticing.

\paragraph{Reproducibility.}
The procedural problem generator, cumulative lesson texts, evaluation code, and full model responses will be released upon publication to support exact reproduction of all results.

\bibliographystyle{plainnat}
\bibliography{references}

\clearpage
\appendix

\section{English Translations of the Cumulative Sparse Lessons (\Bone{}--\Bfour{})}
\label{app:lessons}

All experimental lessons are written in concise Chinese and prepended cumulatively across tiers \Bone{} (Concept), \Btwo{} (+Worked Example), \Bthree{} (+Structural Variants), and \Bfour{} (+Pitfalls \& Extensions). Below are faithful English translations for each topic.

\paragraph{1. \TopicWait{} (First Occurrence of Contiguous Patterns).}
\begin{itemize}[leftmargin=1.5em,itemsep=2pt,topsep=2pt]
  \item[\Bone{}] \emph{Concept:} Symbols are generated independently with fixed probabilities. To wait for a target contiguous word $w$, self-overlaps alter the waiting time. List every nonempty prefix of $w$ and retain those that are also suffixes of $w$ (including $w$ itself). Each retained term contributes the reciprocal of its occurrence probability; summing them yields the expected number of new symbols from an empty history. For $q$ equiprobable symbols, length $j$ contributes $q^j$.
  \item[\Btwo{}] \emph{+Worked Example:} For $w=\texttt{DAD}$ over a uniform 4-symbol source, prefixes are \texttt{D, DA, DAD} and suffixes are \texttt{D, AD, DAD}. Shared terms have lengths 1 and 3, giving $4+64=68$. \texttt{DA} is excluded because it is not a suffix. One can verify via a one-step recurrence on the length of the currently matched target prefix.
  \item[\Bthree{}] \emph{+Structural Variants:} If a short pre-existing history $h$ (not containing $w$) precedes the start, subtract its existing progress from the empty-start expectation: sum the reciprocal probabilities of all nonempty prefixes of $w$ that are also suffixes of $h$. Investing one unit per step and multiplying each active matching chain by the reciprocal of the next symbol's probability (zero on failure) increases expected wealth by 1 per step, and terminal wealth equals the full-word overlap sum. Examples: uniform 4-symbol \texttt{DAD} with history \texttt{BDA} credits \texttt{DA} (16), leaving $68-16=52$; non-uniform $P(\texttt{A})=1/2, P(\texttt{B})=1/3, P(\texttt{C})=1/6$ with target \texttt{CBA} and history \texttt{AC} gives $6\cdot 3\cdot 2 - 6 = 30$.
  \item[\Bfour{}] \emph{+Pitfalls \& Extensions:} When verifying, write two columns---one against the tail of $w$, one against the tail of $h$---comparing both to the start of $w$. Do not keep only the longest match, and do not subtract the raw length of $h$. For uniform 4-symbol \texttt{DDDD} with history \texttt{ADD}, column~1 is $4+16+64+256$ and column~2 is $4+16$, leaving 320. For non-uniform sources, multiply symbol reciprocals letter by letter; equal-length words may contribute differently.
\end{itemize}

\paragraph{2. \TopicPack{} (Grouped Capacity and Ceiling Allocation).}
\begin{itemize}[leftmargin=1.5em,itemsep=2pt,topsep=2pt]
  \item[\Bone{}] \emph{Concept:} Units within one pool can be rearranged freely into containers of capacity $C$; the minimum count is $\lceil \text{total}/C \rceil$. Whether distinct groups may share leftover space determines whether one sums before taking ceilings or vice versa. Merge strictly within permitted pools first, take the ceiling of each independent pool, then sum.
  \item[\Btwo{}] \emph{+Worked Example:} With capacity 10 and two batches of 17 and 23, separation requires $2+3=5$ containers whereas merging requires $\lceil 40/10\rceil = 4$. If both batches are exact multiples of $C$, merging saves nothing.
  \item[\Bthree{}] \emph{+Structural Variants:} When only restricted merges are allowed, first compute each group's unused slack when packed alone. Merging two groups saves at most one container, doing so iff their combined slack is at least $C$. Example: capacity 9, groups $10,12,16,17$ have slacks $8,6,2,1$; disjoint pairing matches group~1 with group~4 to save 1 (the other pair sums to $<9$). For adjacent-only pairing, let $F(i)$ be maximum savings on the first $i$ groups, transitioning via $\max(F(i-1), F(i-2)+\text{saving}(i-1,i))$.
  \item[\Bfour{}] \emph{+Pitfalls \& Extensions:} Confirm whether a merged group can participate in another pair; when each group enters at most one pair, conflicting savings cannot be summed. Track any global cap of at most $k$ pairs. Free merging, full separation, and disjoint pair merging are distinct problems. Exact divisibility yields slack 0.
\end{itemize}

\paragraph{3. \TopicRook{} (Bijective Matching and Forbidden Positions).}
\begin{itemize}[leftmargin=1.5em,itemsep=2pt,topsep=2pt]
  \item[\Bone{}] \emph{Concept:} Matching $n$ distinct objects to $n$ distinct positions bijectively, mark forbidden pairs in an $n\times n$ grid. Let $r_j$ be the number of ways to pick $j$ marked cells with no shared row or column ($r_0=1$). Each choice leaves $(n-j)!$ completions; by inclusion--exclusion, permutations avoiding all marks equal $\sum_j (-1)^j r_j (n-j)!$.
  \item[\Btwo{}] \emph{+Worked Example:} For $n=5$ with marks $(1,1),(1,2),(3,1)$, we have $r_1=3$, $r_2=1$ (only $(1,2)$ and $(3,1)$ coexist), giving $5!-3\cdot 4!+1\cdot 3!=54$.
  \item[\Bthree{}] \emph{+Structural Variants:} Treat $r_j$ as coefficients of a rook polynomial. Disjoint blocks sharing neither rows nor columns multiply. A full $a\times b$ rectangle has coefficients $\binom{a}{j}\binom{b}{j}j!$ (e.g., $2\times 3$ gives $1+6x+6x^2$; an independent cell multiplies by $1+x$). For overlapping boards, branch on a cell: omit it (delete cell) or select it (delete its row and column, multiply by $x$).
  \item[\Bfour{}] \emph{+Pitfalls \& Extensions:} For exactly $t$ hits, sum $\sum_{j=t}^n (-1)^{j-t}\binom{j}{t}r_j(n-j)!$ (since an $h$-hit matching is counted $\binom{h}{j}$ times and alternating summation isolates $h=t$; in the $n=5$ example, $t=1$ gives $3\cdot 4!-2\cdot 1\cdot 3!=60$). Row-by-row DP tracking occupied columns and hit count is also valid. Blocks sharing any row or column cannot be multiplied directly.
\end{itemize}

\paragraph{4. \TopicBeta{} (Power-Paired Definite Integrals).}
\begin{itemize}[leftmargin=1.5em,itemsep=2pt,topsep=2pt]
  \item[\Bone{}] \emph{Concept:} For non-negative integers $a,b$, define $J(a,b) = \int_0^1 t^a(1-t)^b\,dt = a!b!/(a+b+1)!$ via integration by parts. On other intervals, linearly rescale endpoints to $[0,1]$, preserving scaling factors from the integrand and differential.
  \item[\Btwo{}] \emph{+Worked Example:} For $\int_{-2}^1 (x+2)^2(1-x)^2\,dx$, set $t=(x+2)/3$; each parenthesized factor contributes $3^2$ and $dx$ contributes $3$, yielding $3^5\cdot 2!2!/5! = 81/10$.
  \item[\Bthree{}] \emph{+Structural Variants:} With $t=x^p$, $dt=px^{p-1}dx$. With $t=x/(1+x)$, $x=t/(1-t)$ and $dx=dt/(1-t)^2$, mapping $[0,\infty)$ to $[0,1]$ (e.g., $\int_0^\infty x^2/(1+x)^7 dx = J(2,3) = 1/60$). Additional polynomial factors split linearly and simplify via $J(a+1,b)/J(a,b)=(a+1)/(a+b+2)$.
  \item[\Bfour{}] \emph{+Pitfalls \& Extensions:} Apply sequentially in two variables: on the standard triangle $u,v\ge 0, u+v\le 1$, $\iint u^a v^b(1-u-v)^c\,du\,dv = a!b!c!/(a+b+c+2)!$ (proved by fixing $u$ and setting $v=(1-u)t$). For intercepts $h,k$, substituting $x=hu, y=kv$ multiplies the area element by $hk$. Common factors cancel in weighted means. Verify $0!=1$, transformed limits, Jacobians, and $+1$ exponent shifts separately.
\end{itemize}

\clearpage
\section{Complete 20-Cell Efficiency Matrices (All Four Models)}
\label{app:cells}

\Cref{tab:all_cells_hq}, \Cref{tab:all_cells_luna}, and \Cref{tab:all_cells_terra} report baseline \Bzero{} mean generated tokens, aggregate generated-token savings across \Bone{}--\Bfour{}, and \Bthree{} net total-token savings for every topic--level cell on all four models (matched both-correct pairs).

\begin{table}[htbp]
\centering
\caption{\textbf{Complete 20-cell (\texttt{Topic} $\times$ \texttt{Level}) efficiency matrix for \Hydrogen{} and \Qwen{} (matched both-correct pairs).} Boldface highlights cells where \Bthree{} generated-token savings exceed $+30\%$ or scope-mismatch interference exceeds $-20\%$.}
\label{tab:all_cells_hq}
\scriptsize
\setlength{\tabcolsep}{2.7pt}
\renewcommand{\arraystretch}{1.10}
\begin{tabular}{@{}l rrrrrr | rrrrrr@{}}
\toprule
& \multicolumn{6}{c|}{\textbf{\Hydrogen{}}} & \multicolumn{6}{c}{\textbf{\Qwen{}}} \\
\textbf{Cell} & \textbf{B0 Gen} & \textbf{B1 Gen} & \textbf{B2 Gen} & \textbf{B3 Gen} & \textbf{B4 Gen} & \textbf{B3 Tot} & \textbf{B0 Gen} & \textbf{B1 Gen} & \textbf{B2 Gen} & \textbf{B3 Gen} & \textbf{B4 Gen} & \textbf{B3 Tot} \\
\midrule
\texttt{wait-1} & 1,296 & $+23.9\%$ & $+25.3\%$ & $\mathbf{+33.1\%}$ & $+39.0\%$ & $+3.4\%$  & 1,794  & $+67.4\%$ & $+46.7\%$ & $\mathbf{+74.9\%}$ & $+69.3\%$ & $+49.7\%$ \\
\texttt{wait-2} & 2,282 & $+47.2\%$ & $+40.1\%$ & $\mathbf{+40.6\%}$ & $+45.4\%$ & $+22.6\%$ & 3,637  & $+64.7\%$ & $+61.6\%$ & $\mathbf{+77.7\%}$ & $+51.2\%$ & $+64.6\%$ \\
\texttt{wait-3} & 2,642 & $+32.7\%$ & $+22.0\%$ & $\mathbf{+34.1\%}$ & $+22.3\%$ & $+18.7\%$ & 4,810  & $+73.3\%$ & $+42.6\%$ & $\mathbf{+55.4\%}$ & $+64.5\%$ & $+46.1\%$ \\
\texttt{wait-4} & 4,562 & $+1.2\%$  & $+0.3\%$  & $\mathbf{+47.6\%}$ & $+40.2\%$ & $+38.0\%$ & 10,544 & $\mathbf{-26.8\%}$ & $\mathbf{-35.0\%}$ & $\mathbf{+47.1\%}$ & $+55.9\%$ & $+42.9\%$ \\
\texttt{wait-5} & 4,750 & $-3.6\%$  & $+11.3\%$ & $\mathbf{+43.9\%}$ & $+42.0\%$ & $+34.7\%$ & 13,013 & $\mathbf{-68.8\%}$ & $\mathbf{-31.4\%}$ & $\mathbf{+48.0\%}$ & $+27.4\%$ & $+44.5\%$ \\
\midrule
\texttt{pack-1} &   774 & $+27.7\%$ & $+2.2\%$  & $-10.6\%$ & $+14.5\%$ & $-40.8\%$ & 15,552 & $+62.2\%$ & $+32.3\%$ & $\mathbf{+61.1\%}$ & $+62.6\%$ & $+58.6\%$ \\
\texttt{pack-2} & 1,395 & $+59.6\%$ & $+56.1\%$ & $\mathbf{+53.3\%}$ & $+57.5\%$ & $+29.2\%$ & 7,901  & $+74.2\%$ & $+68.5\%$ & $\mathbf{+75.9\%}$ & $+77.5\%$ & $+70.8\%$ \\
\texttt{pack-3} & 1,509 & $+43.8\%$ & $+45.3\%$ & $\mathbf{+37.0\%}$ & $+35.8\%$ & $+15.8\%$ & 6,546  & $+82.1\%$ & $+82.4\%$ & $\mathbf{+69.4\%}$ & $+58.4\%$ & $+63.1\%$ \\
\texttt{pack-4} & 2,001 & $+12.6\%$ & $+10.5\%$ & $+9.0\%$  & $+10.4\%$ & $-5.0\%$  & 8,538  & $+55.0\%$ & $+45.7\%$ & $\mathbf{+52.3\%}$ & $+62.3\%$ & $+47.7\%$ \\
\texttt{pack-5} & 3,167 & $+9.6\%$  & $+14.9\%$ & $+14.1\%$ & $+18.1\%$ & $+4.5\%$  & 6,340  & $+36.2\%$ & $+35.1\%$ & $\mathbf{+32.7\%}$ & $+24.7\%$ & $+27.1\%$ \\
\midrule
\texttt{rook-1} &   567 & $-2.6\%$  & $+2.4\%$  & $+7.2\%$  & $+3.6\%$  & $-41.4\%$ &    467 & $+6.5\%$  & $+21.0\%$ & $+21.1\%$ & $+15.4\%$ & $-36.1\%$ \\
\texttt{rook-2} & 1,231 & $+4.3\%$  & $+20.2\%$ & $+16.4\%$ & $+11.8\%$ & $-9.4\%$  &    733 & $+18.2\%$ & $+24.8\%$ & $-0.8\%$  & $+19.5\%$ & $-36.7\%$ \\
\texttt{rook-3} & 2,206 & $+18.4\%$ & $+12.5\%$ & $+20.1\%$ & $+15.1\%$ & $+4.7\%$  &  2,775 & $+8.6\%$  & $+13.5\%$ & $+24.8\%$ & $+35.7\%$ & $+12.3\%$ \\
\texttt{rook-4} & 5,454 & $+12.2\%$ & $+9.1\%$  & $+14.0\%$ & $+6.1\%$  & $+7.7\%$  &  8,161 & $+7.9\%$  & $-8.6\%$  & $-2.7\%$  & $\mathbf{-21.7\%}$ & $-6.5\%$  \\
\texttt{rook-5} & 7,879 & $-0.2\%$  & $+8.1\%$  & $+9.7\%$  & $+9.7\%$  & $+5.4\%$  & 13,152 & $+17.5\%$ & $+11.9\%$ & $+3.7\%$  & $+17.9\%$ & $+1.3\%$  \\
\midrule
\texttt{beta-1} &   840 & $+22.5\%$ & $+29.5\%$ & $+23.5\%$ & $+30.6\%$ & $-9.0\%$  &    331 & $-1.7\%$  & $+3.5\%$  & $+11.1\%$ & $+10.3\%$ & $-51.2\%$ \\
\texttt{beta-2} & 1,168 & $+12.8\%$ & $+17.4\%$ & $+15.4\%$ & $+14.0\%$ & $-8.0\%$  &  1,345 & $+42.1\%$ & $+45.0\%$ & $\mathbf{+45.8\%}$ & $+42.6\%$ & $+23.9\%$ \\
\texttt{beta-3} & 1,286 & $+10.0\%$ & $+11.4\%$ & $+6.8\%$  & $+13.6\%$ & $-14.0\%$ &    812 & $\mathbf{-21.3\%}$ & $-1.7\%$  & $-10.2\%$ & $-8.2\%$  & $-37.4\%$ \\
\texttt{beta-4} & 1,471 & $+14.6\%$ & $+14.1\%$ & $+9.3\%$  & $+6.6\%$  & $-9.1\%$  &  1,061 & $-19.6\%$ & $-13.6\%$ & $\mathbf{-30.8\%}$ & $-12.4\%$ & $-49.4\%$ \\
\texttt{beta-5} & 1,662 & $-11.7\%$ & $-3.1\%$  & $-14.5\%$ & $+7.6\%$  & $-29.2\%$ &  1,577 & $\mathbf{-35.3\%}$ & $\mathbf{-27.4\%}$ & $\mathbf{-29.8\%}$ & $\mathbf{+38.3\%}$ & $-42.6\%$ \\
\bottomrule
\end{tabular}
\end{table}

\begin{table}[htbp]
\centering
\caption{\textbf{Complete 20-cell accuracy and efficiency matrix for \Luna{} (matched both-correct pairs).} Reports exact accuracy out of 10 across \Bzero{}--\Bfour{}, \Bzero{} mean generated tokens, aggregate generated-token savings across \Bone{}--\Bfour{}, and \Bthree{} net total-token savings.}
\label{tab:all_cells_luna}
\scriptsize
\setlength{\tabcolsep}{3.6pt}
\renewcommand{\arraystretch}{1.10}
\begin{tabular}{@{}l ccccc | r rrrrr@{}}
\toprule
\textbf{Cell} & \textbf{B0 Acc} & \textbf{B1 Acc} & \textbf{B2 Acc} & \textbf{B3 Acc} & \textbf{B4 Acc} & \textbf{B0 Gen} & \textbf{B1 Gen} & \textbf{B2 Gen} & \textbf{B3 Gen} & \textbf{B4 Gen} & \textbf{B3 Tot} \\
\midrule
\texttt{wait-1} & 10 & 10 & 10 & 10 & 10 &   493 & $+63.8\%$ & $+66.0\%$ & $\mathbf{+69.1\%}$ & $+68.0\%$ & $-15.7\%$ \\
\texttt{wait-2} & 10 & 10 & 10 & 10 & 10 &   758 & $+71.2\%$ & $+71.2\%$ & $\mathbf{+72.4\%}$ & $+72.6\%$ & $+12.7\%$ \\
\texttt{wait-3} & 10 &  9 & 10 & 10 & 10 &   578 & $+43.9\%$ & $+48.9\%$ & $\mathbf{+46.0\%}$ & $+50.3\%$ & $-24.4\%$ \\
\texttt{wait-4} &  9 &  8 & 10 & 10 & 10 & 2,723 & $+4.6\%$  & $-7.8\%$  & $\mathbf{+78.5\%}$ & $+81.2\%$ & $+59.3\%$ \\
\texttt{wait-5} &  8 &  8 &  8 &  9 &  7 & 2,744 & $\mathbf{-68.8\%}$ & $\mathbf{-31.5\%}$ & $\mathbf{+75.4\%}$ & $+76.5\%$ & $+57.2\%$ \\
\midrule
\texttt{pack-1} &  3 &  9 &  7 & 10 &  8 & 2,538 & $+41.8\%$ & $+45.8\%$ & $\mathbf{+30.4\%}$ & $+42.3\%$ & $+16.5\%$ \\
\texttt{pack-2} &  9 & 10 & 10 & 10 & 10 & 1,335 & $+87.3\%$ & $+86.6\%$ & $\mathbf{+85.9\%}$ & $+87.3\%$ & $+55.4\%$ \\
\texttt{pack-3} & 10 & 10 & 10 &  9 &  9 &   830 & $+66.7\%$ & $+65.8\%$ & $\mathbf{+57.0\%}$ & $+59.3\%$ & $+13.2\%$ \\
\texttt{pack-4} &  7 &  9 & 10 & 10 & 10 &   809 & $+44.6\%$ & $+38.4\%$ & $\mathbf{+38.4\%}$ & $+35.5\%$ & $-1.8\%$  \\
\texttt{pack-5} & 10 & 10 & 10 &  9 &  9 & 1,169 & $+20.5\%$ & $+12.0\%$ & $+7.1\%$  & $+26.8\%$ & $-17.3\%$ \\
\midrule
\texttt{rook-1} & 10 & 10 & 10 & 10 & 10 &   181 & $+11.0\%$ & $+17.0\%$ & $+11.7\%$ & $+7.2\%$  & $-106.8\%$ \\
\texttt{rook-2} & 10 & 10 & 10 & 10 & 10 &   240 & $+8.1\%$  & $+19.8\%$ & $+20.1\%$ & $+10.6\%$ & $-80.7\%$  \\
\texttt{rook-3} & 10 & 10 & 10 & 10 & 10 &   488 & $+10.8\%$ & $+15.3\%$ & $+25.2\%$ & $+14.3\%$ & $-35.2\%$  \\
\texttt{rook-4} &  7 &  6 &  8 &  9 &  6 & 1,585 & $\mathbf{-26.2\%}$ & $+0.6\%$  & $-7.8\%$  & $-6.4\%$  & $-26.8\%$  \\
\texttt{rook-5} &  8 &  8 &  7 &  4 &  8 & 3,352 & $+20.9\%$ & $+11.2\%$ & $+15.9\%$ & $+18.8\%$ & $+2.0\%$   \\
\midrule
\texttt{beta-1} & 10 & 10 & 10 & 10 & 10 &   172 & $+20.0\%$ & $+8.7\%$  & $+8.3\%$  & $+25.8\%$ & $-109.4\%$ \\
\texttt{beta-2} & 10 & 10 & 10 & 10 &  9 &   385 & $+22.3\%$ & $+26.8\%$ & $+23.7\%$ & $+22.5\%$ & $-40.6\%$  \\
\texttt{beta-3} & 10 & 10 &  9 & 10 &  9 &   263 & $-10.5\%$ & $\mathbf{-30.2\%}$ & $-0.6\%$  & $-3.6\%$  & $-84.1\%$  \\
\texttt{beta-4} & 10 & 10 & 10 & 10 & 10 &   321 & $\mathbf{-20.2\%}$ & $\mathbf{-22.4\%}$ & $-17.7\%$ & $-9.0\%$  & $-81.3\%$  \\
\texttt{beta-5} &  9 & 10 & 10 & 10 & 10 &   323 & $-6.0\%$  & $-11.2\%$ & $-9.0\%$  & $+14.7\%$ & $-72.4\%$  \\
\bottomrule
\end{tabular}
\end{table}

\begin{table}[htbp]
\centering
\caption{\textbf{Complete 20-cell accuracy and efficiency matrix for \Terra{} (matched both-correct pairs).} Reports exact accuracy out of 10 across \Bzero{}--\Bfour{}, \Bzero{} mean generated tokens, aggregate generated-token savings across \Bone{}--\Bfour{}, and \Bthree{} net total-token savings.}
\label{tab:all_cells_terra}
\scriptsize
\setlength{\tabcolsep}{3.6pt}
\renewcommand{\arraystretch}{1.10}
\begin{tabular}{@{}l ccccc | r rrrrr@{}}
\toprule
\textbf{Cell} & \textbf{B0 Acc} & \textbf{B1 Acc} & \textbf{B2 Acc} & \textbf{B3 Acc} & \textbf{B4 Acc} & \textbf{B0 Gen} & \textbf{B1 Gen} & \textbf{B2 Gen} & \textbf{B3 Gen} & \textbf{B4 Gen} & \textbf{B3 Tot} \\
\midrule
\texttt{wait-1} & 10 & 10 & 10 & 10 & 10 &   297 & $+68.9\%$ & $+68.6\%$ & $\mathbf{+69.8\%}$ & $+72.8\%$ & $-55.4\%$ \\
\texttt{wait-2} & 10 & 10 & 10 & 10 & 10 &   561 & $+82.0\%$ & $+80.4\%$ & $\mathbf{+81.3\%}$ & $+81.0\%$ & $+2.8\%$  \\
\texttt{wait-3} & 10 & 10 & 10 & 10 & 10 &   512 & $+66.0\%$ & $+65.6\%$ & $\mathbf{+65.2\%}$ & $+66.4\%$ & $-16.3\%$ \\
\texttt{wait-4} & 10 & 10 & 10 & 10 & 10 & 1,036 & $+33.4\%$ & $+31.9\%$ & $\mathbf{+72.0\%}$ & $+73.2\%$ & $+26.1\%$ \\
\texttt{wait-5} & 10 & 10 & 10 & 10 & 10 & 1,050 & $+20.0\%$ & $+12.2\%$ & $\mathbf{+71.2\%}$ & $+72.8\%$ & $+25.9\%$ \\
\midrule
\texttt{pack-1} &  8 & 10 & 10 & 10 & 10 &   711 & $+78.4\%$ & $+75.5\%$ & $\mathbf{+76.7\%}$ & $+84.0\%$ & $+25.6\%$ \\
\texttt{pack-2} & 10 & 10 & 10 & 10 & 10 &   580 & $+71.2\%$ & $+75.0\%$ & $\mathbf{+78.4\%}$ & $+81.7\%$ & $+17.4\%$ \\
\texttt{pack-3} & 10 & 10 & 10 & 10 & 10 &   308 & $+45.7\%$ & $+41.2\%$ & $\mathbf{+42.0\%}$ & $+44.7\%$ & $-41.8\%$ \\
\texttt{pack-4} & 10 & 10 & 10 & 10 & 10 &   344 & $+13.0\%$ & $+10.1\%$ & $+16.9\%$ & $+25.7\%$ & $-49.3\%$ \\
\texttt{pack-5} & 10 & 10 & 10 & 10 & 10 &   535 & $+16.1\%$ & $+14.4\%$ & $+23.6\%$ & $+24.6\%$ & $-26.5\%$ \\
\midrule
\texttt{rook-1} & 10 & 10 & 10 & 10 & 10 &   106 & $+12.8\%$ & $-2.6\%$  & $-1.3\%$  & $+9.3\%$  & $-150.9\%$ \\
\texttt{rook-2} & 10 & 10 & 10 & 10 & 10 &   143 & $+8.7\%$  & $-4.4\%$  & $+2.7\%$  & $+1.5\%$  & $-125.0\%$ \\
\texttt{rook-3} & 10 & 10 & 10 & 10 & 10 &   390 & $+30.1\%$ & $+22.1\%$ & $\mathbf{+30.7\%}$ & $+27.2\%$ & $-42.1\%$ \\
\texttt{rook-4} & 10 &  9 & 10 & 10 & 10 &   748 & $+9.5\%$  & $+11.6\%$ & $+9.7\%$  & $+6.8\%$  & $-30.0\%$ \\
\texttt{rook-5} & 10 &  9 & 10 & 10 & 10 & 1,173 & $+14.9\%$ & $+15.8\%$ & $+18.8\%$ & $+6.3\%$  & $-9.4\%$  \\
\midrule
\texttt{beta-1} & 10 & 10 & 10 & 10 & 10 &   123 & $+24.4\%$ & $+22.3\%$ & $+19.7\%$ & $+21.7\%$ & $-131.8\%$ \\
\texttt{beta-2} & 10 & 10 & 10 & 10 & 10 &   208 & $+11.2\%$ & $+10.4\%$ & $+18.9\%$ & $+9.9\%$  & $-84.3\%$  \\
\texttt{beta-3} & 10 & 10 & 10 & 10 & 10 &   205 & $-2.0\%$  & $+3.8\%$  & $+6.6\%$  & $+9.9\%$  & $-96.4\%$  \\
\texttt{beta-4} & 10 & 10 & 10 & 10 & 10 &   236 & $0.0\%$   & $+5.8\%$  & $+6.5\%$  & $+15.6\%$ & $-80.3\%$  \\
\texttt{beta-5} & 10 & 10 & 10 & 10 & 10 &   220 & $\mathbf{-52.4\%}$ & $\mathbf{-45.1\%}$ & $\mathbf{-35.2\%}$ & $\mathbf{+21.2\%}$ & $-110.6\%$ \\
\bottomrule
\end{tabular}
\end{table}

\end{document}